\documentclass{article}

\PassOptionsToPackage{numbers,compress}{natbib}

\usepackage[main,final]{neurips_2026}

\usepackage[utf8]{inputenc} 
\usepackage[T1]{fontenc}    
\usepackage{url}            
\usepackage{booktabs}       
\usepackage{amsfonts}       
\usepackage{hyperref}
\usepackage{nicefrac}       
\usepackage{microtype}      
\usepackage{xcolor}         
\usepackage{wrapfig}

\newcommand{\ie}{\emph{i.e.,}}
\newcommand{\eg}{\emph{e.g.,}}

\AtBeginDocument{
    \setlength{\abovedisplayskip}{5pt}
    \setlength{\belowdisplayskip}{5pt}
    \setlength{\abovedisplayshortskip}{3pt}
    \setlength{\belowdisplayshortskip}{3pt}
}

\title{Beyond Eigenfunctions: Divergence Principal Functions for Representation Learning}

\newcommand{\X}{\mathcal X}

\newcommand{\dd}{\mathrm d}

\author{%
  Ritabrata Ray \\
  Carnegie Mellon University\\
   \And
  Sahil Dharod \\
  Carnegie Mellon University\\
    \And
  Burak Var{\i}c{\i} \\
  University of Delaware
   \And
  Nicholas M. Boffi \\
  Carnegie Mellon University\\
   \And
  Pradeep Ravikumar\\
  Carnegie Mellon University\\
}

\begin{document}

\maketitle

\begin{abstract}
    Recent work has shown that contrastive representation learning can often be understood as estimating a positive-pair, PMI-like affinity, whose spectral factorization yields useful eigenfunction representations. This paper asks what happens beyond squared-error spectral geometry. Modern representation learning objectives are rarely pure $\ell_2$ kernel approximation objectives: they use conditional KL, InfoNCE, JS/NCE, Brier, Hellinger, least-squares ratio fitting, and other statistical discrepancies. We show that these discrepancies do not just provide alternative estimators of the same affinity; they induce different local geometries for the extraction of low-rank representations. To formalize this, we introduce divergence principal functions, a loss-consistent generalization of eigenfunctions. Eigenfunctions are recovered as the special case corresponding to squared-error geometry. For smooth discrepancies, we show that divergence principal functions locally solve a weighted spectral approximation problem, with weights given by the curvature of the divergence at the target affinity. This provides a loss-consistent bridge from positive-pair learning objectives to representation geometry and clarifies when spectral representations are appropriate and when they are mismatched to the training objective.
\end{abstract}
\section{Introduction}\label{sec:introduction}
Self-supervised representation learning (SSL) is typically described operationally: form two related views of the same datum, train a model to assign them high similarity, and use the learned similarity to produce representations. This recipe covers a wide range of positive-pair mechanisms, including data augmentation~\citep{chen2020simclr,he2020moco,grill2020byol,zbontar2021barlow,bardes2022vicreg}, temporal adjacency~\citep{oord2018representation,sermanet2018time}, multimodal correspondence~\citep{radford2021clip}, co-occurrence~\citep{mikolov2013word2vec,pennington2014glove}, and neighborhood relations~\citep{hadsell2006dimensionality,wu2018instance}. At the population level, such a mechanism induces a joint distribution $p^+(x,x')$ over related pairs. Comparing this joint distribution to the independent-pair baseline $\mu(x,x') \coloneqq p(x)p(x')$ reveals the fundamental affinity
\begin{equation}
    K^\star(x,x')
    \coloneqq
    \frac{p^+(x,x')}{p(x)p(x')},
    \quad
    S^\star(x,x') \coloneqq \log K^\star(x,x').
    \label{eq:intro-density-ratio}
\end{equation}
The log-affinity $S^\star$ is a \emph{pointwise-mutual-information} (PMI)-like score, measuring how much more likely the pair $(x,x')$ is under the positive-pair mechanism than under independence. This PMI interpretation has long been recognized in word-embedding analyses~\citep{levy2014neural,arora2016latent,allen2019analogies}
and in contrastive learning~\citep{oord2018representation,wang2020alignment,tian2020contrastive}. We focus on SSL through positive-pair objectives that can be expressed as low-rank approximation of a fixed scalar pairwise affinity. Hence, reconstruction-based objectives, including MAE and autoregressive modeling, are outside the scope of the present framework.

\noindent\textbf{The kernel-factorization story and where it stops.} A growing body of work shows that many contrastive and SSL objectives can be read as estimating $K^\star$ or $S^\star$, and that spectral procedures (kernel PCA, Markov eigendecompositions, SVDs) recover useful representations from this kernel~\citep{haochen2021provable,johnson2023contrastive,balestriero2022contrastive,tosh2021contrastive,saunshi2019theoretical,cabannes2023ssl,simon2023spectral,uesaka2025weighted,zhai2025contextures,varici2025eigenfunction,reizinger2024cross,rusak2025infonce,xu2024dependence,deng2025neural}. This view connects modern SSL to classical methods such as kernel PCA~\citep{scholkopf1998nonlinear}, Laplacian eigenmaps~\citep{belkin2003laplacian}, diffusion maps~\citep{coifman2006diffusion}, and density-ratio estimation~\citep{sugiyama2012density}, and explains why dot-product contrastive models often recover PMI scores~\citep{levy2014neural,allen2019analogies}. 

However, identifying the target affinity $K^\star$ does not specify how that affinity should be compressed into a finite-dimensional representation. The standard eigenfunction picture answers this question only for one particular geometry: squared-error approximation in $L^2(p\otimes p)$. Let $A^\star$ be a general affinity (for example, $K^\star$, $S^\star$ and we will see more examples later). Specifically, if one seeks a rank-$r$ kernel approximation by minimizing
\begin{equation}
    \E_{p(x)p(x')}
    \left[
        \left(A^\star(x,x') - \langle \Phi(x),\Phi(x')\rangle\right)^2
    \right],
    \label{eq:intro-l2-factorization}
\end{equation}
then the solution is given by the leading eigenfunctions of the integral operator associated with $A^\star$, as shown by the seminal results~\citep{schmidt1907theorie,eckart1936approximation,mirsky1960symmetric}. Modern losses, however, are rarely pure $L^2$: they use conditional likelihoods and InfoNCE~\citep{oord2018representation,poole2019variational}, KL/reverse-KL variational forms~\citep{nguyen2010estimating,nowozin2016fgan,belghazi2018mine}, Jensen--Shannon and noise-contrastive classification~\citep{gutmann2010nce,gutmann2012nce}, Brier and other proper losses~\citep{brier1950verification,gneiting2007strictly,reid2010composite,Buja2005LossFF}, Hellinger and $\chi^2$ discrepancies~\citep{liese2006divergences}, least-squares ratio fitting~\citep{kanamori2009least,sugiyama2008directkliep}, and integral probability metrics such as MMD and Wasserstein~\citep{muller1997integral,gretton2012kernel,arjovsky2017wasserstein}. Many studies also question whether spectral views fully capture what contrastive losses optimize~\citep{tschannen2020mutual,saunshi2022understanding,wang2020alignment}, connecting InfoNCE to mutual-information estimation more broadly~\citep{poole2019variational,mcallester2020formal,guo2025representation}, though recent findings suggest the benefits of contrastive learning stem more from learning structured density ratios than from accurate mutual information estimation itself~\citep{ryu2026contrastive}.

The central claim of this paper is that these losses do not merely provide different estimators of the same affinity but induce different geometries on the affinity, thereby making different notions of low-rank factors principal. A loss determines which errors in the pairwise affinity matter: some objectives emphasize errors on high-probability positive pairs, others emphasize relative errors in low-affinity regions. 
Consequently, ordinary eigenfunctions are not a universal representation object but the answer to a particular geometry. This parallels classical weighted low-rank approximation~\citep{srebro2003weighted,udell2016generalized}, but has not been systematically applied to the SSL loss landscape.

\noindent\textbf{Divergence principal functions.} We formalize the loss-consistent alternative as \emph{divergence principal functions} (DPFs). Given a target affinity $A^\star$ and a pointwise discrepancy $d$, the order-$r$ DPF problem is \looseness=-1
\begin{equation}
    \min_{\Phi:\mathcal X\to \mathbb R^r}
    \E_{p(x)p(x')}
    \left[
        d\!\left(
            A^\star(x,x'),
            \langle \Phi(x),\Phi(x')\rangle
        \right)
    \right].
    \label{eq:intro-dpf}
\end{equation}
When $d(a,b)=(a-b)^2$, this reduces to the usual spectral problem. For a general discrepancy, the principal functions depend on the statistical geometry of the objective. DPFs thus extend the spectral view from squared-error approximation to the non-Euclidean geometries used by modern representation learning losses.
Consider a general discrepancy $d$ such that $d(a,b)$ is smooth in its second argument and minimized at $b=a$. Then, near an exact fit, a third-order Taylor expansion gives
\begin{equation}\label{eq:local-curvature}
  d(a,b) \;=\; \frac12\, w(a)\,(b-a)^2 + O(|b-a|^3),
  \qquad
  w(a)\coloneqq\partial_b^2 d(a,b)|_{b=a}.
\end{equation}
So a smooth DPF objective is locally a \emph{weighted} spectral approximation problem, with weights given by the curvature of $d$ at the target affinity. A loss does not just choose an estimator of $K^\star$; it selects which errors in the affinity matter, and therefore which low-rank factors are principal.

A key consequence is coordinate-dependent: for a smooth $f$-divergence between $K^\star\mu$ and $K\mu$, the ratio-coordinate and the log-affinity score coordinate have different local curvature weights in their expansions (see Appendix~\ref{app:proofs}). Thus, fitting the density ratio and fitting its logarithm are not merely different parameterizations of the same spectral problem, as they induce different local geometries. This is especially relevant for InfoNCE-style objectives~\cite{oord2018representation,poole2019variational,mcallester2020formal}, whose softmax form naturally fits log-affinities up to normalization-dependent gauge terms.

\noindent\textbf{Contributions.} This paper makes the following contributions:
\begin{enumerate}[leftmargin=*,topsep=0pt,itemsep=0pt]
    \item \textbf{A loss-consistency critique of spectral representation learning.} We clarify that eigenfunctions are optimal for squared-error kernel approximation, but need not be optimal for the KL-like, JS-like, Brier, Hellinger, and conditional-softmax objectives commonly used in representation learning. \looseness=-1

    \item \textbf{Divergence principal functions.}
    We introduce DPF as the low-rank affinity factors selected by a statistical discrepancy, and show that smooth DPF objectives locally reduce to a weighted spectral approximation where weights are given by the curvature of the discrepancy at the target affinity. This results in a \emph{modular map} from objectives to \emph{factorization geometries}, and we corroborate this framework with controlled and real-data experiments.\looseness=-1

    \item \textbf{Coordinate-dependent local geometries for $f$-divergences.}
    We derive the local metrics induced by smooth $f$-divergences in both ratio coordinates and log-affinity coordinates. In ratio coordinates, the local weight scales as $1/K^\star$, whereas in score coordinates it scales as $K^\star$ which explains the different principal factors yielded by ratio fitting and score fitting, even when they target the same positive-pair relation.
\end{enumerate}

\section{Background \& Framework}
\label{sec:positive-pairs}

We first discuss the positive-pair distribution and four fitting coordinates---ratio, score, conditional, and posterior--- and frame the common objectives as a \emph{master objective} with three orthogonal design axes: discrepancy $d$, parameterization, and normalization. 

\subsection{Positive-pair distributions and coordinates}\label{sec:coordinates}

A common representation learning pipeline draws $x\sim p(\cdot)$ from an unknown data distribution and an augmentation $x'$ from a known process $p^+(x'\mid x)$, producing the \emph{positive-pair distribution} $p^+$ on $\X\times\X$. Let $\mu=p\otimes p$ denote the product of marginals. Assuming $p^+\ll\mu$, define
\begin{equation}
    K^\star(x,x')
    \coloneqq
    \frac{\dd p^+}{\dd \mu}(x,x'),
    \qquad
    \E_\mu[K^\star]=1.
    \label{eq:kstar-main}
\end{equation}
In augmentation-based settings, one often has \emph{marginal preservation}, \ie $p^+(x)=p(x)$, so that $p^+(x'\mid x)=K^\star(x,x')p(x')$, making $K^\star$ both a joint and a conditional density ratio. The same positive-pair relation can be written in several different coordinates:
\begin{alignat*}{2}
    \text{ratio: }&K^\star(x,x'),
    &\quad \text{conditional: }&q^\star(x'\mid x)=p^+(x'\mid x),\\
    \text{score: }&S^\star(x,x')=\log K^\star(x,x'),
    &\quad \text{posterior: }&\eta^\star(x,x')=\Pr(Y=1\mid x,x').
\end{alignat*}
The posterior coordinate arises from mixing positives and negatives: if $Y\sim\mathrm{Bernoulli}(\pi)$, $Z=(x,x')\sim p^+$ when $Y=1$, and $Z\sim\mu$ when $Y=0$, then by Bayes theorem,
\begin{equation}
    \eta^\star(z)=\frac{\pi K^\star(z)}{\pi K^\star(z)+1-\pi},
    \qquad
    \log\frac{\eta^\star(z)}{1-\eta^\star(z)}
    =\log K^\star(z)+\log\frac{\pi}{1-\pi}.
    \label{eq:posterior-coordinate-main}
\end{equation}

Note that we focus on these coordinates rather than the positive-pair distribution $p^+$ because often learning them is computationally easier than learning the joint distribution $p^+$ directly, which is generally intractable in a high-dimensional space. The coordinates above focus only on the relative difference between the distributions, bypassing the need to model the complex global structure of the data. Therefore, such density ratio coordinates can be estimated directly by training a binary classifier to distinguish between ``positive'' samples (from the joint distribution) and ``negative'' or noise samples (from the product of marginals). 
Although these coordinates are equivalent before approximation, they are \emph{not} equivalent under low-rank representations: a rank-$r$ approximation to $K^\star$ need not correspond to the exponential of a rank-$r$ approximation to $S^\star$. This difference would be an artifact of the local geometry (curvature) of the chosen discrepancy at the optimal affinity.

\subsection{The master objective and three design axes}\label{sec:master-objective}

A typical SSL objective parameterizes an unnormalized nonnegative affinity $\widetilde K_\theta(x,x') = \exp(s_\theta(x,x'))$ for a neural score $s_\theta$, applies a normalization operator $\mathcal N$ to produce a model pair distribution $p_\theta = \mathcal N[\widetilde K_\theta]$, and minimizes a discrepancy between $p^+$ and~$p_\theta$: 
\begin{equation}
    \min_\theta\; d(p^+,\, p_\theta).
    \label{eq:master-objective}
\end{equation}
This separates three design axes that the literature usually entangles: (i)~the \textbf{geometry} of the statistical discrepancy $d$, that determines which distributional errors matter; (ii)~the \textbf{parameterization} $s_\theta$ or $\widetilde K_\theta$, which determines which affinities can be represented; and (iii)~the \textbf{normalization} $\mathcal N$, which determines whether one fits a global pair distribution, a per-anchor conditional, or an unnormalized energy. The thesis of this paper is that the first axis should also determine the \emph{geometry} used to extract finite-dimensional features. We briefly describe the second and third axes here, then collect concrete examples in Section~\ref{sec:instantiations}.

\noindent\textbf{Normalization strategies.}
\emph{Global normalization} sets $p_\theta^{\mathrm{glob}}(x,x')=K_\theta(x,x')\mu(x,x')$ with $K_\theta=\widetilde K_\theta/Z_\theta$, where $Z_\theta=\E_\mu[\widetilde K_\theta]$ is the partition function. This is the natural form for explicit ratio estimation, since $\E_\mu[K_\theta]=1$, and it corresponds to the ratio coordinate. 
In \emph{conditional normalization}, we model a per-anchor softmax, fixing the anchor marginal $p(x)$, and normalize over candidates, which introduces an additional coordinate called \emph{conditional gauge}. For a log-ratio score coordinate $s_\theta$, such that $\widetilde K_\theta(x,x') = \exp{(s_\theta(x,x'))}$, define the conditional gauge as
\begin{equation}\label{eq:conditional-model}
    q_\theta(x'\mid x)\vcentcolon =\frac{\exp{ ( s_\theta(x,x'))}p(x') }{Z_\theta(x)},
    \qquad
    Z_\theta(x)=\E_{p(x')}\exp{(s_\theta(x,x'))},
\end{equation}
and the corresponding pair distribution as $p_\theta^{\mathrm{cond}}(x,x')=p(x)\,q_\theta(x'\mid x)$. Note that this conditional gauge $q_S$ is defined in this way so that an estimation $q_S(x' \mid x)/p(x')$ would lead to estimation of the ratio-coordinate $K^\star$. Observe that for any anchor function $c(x)$, we have $q_{S+c}=q_S$ for score $S$. Hence, conditional objectives identify $S^\star$ only modulo anchor-dependent gauges. 
\begin{lemma}[Conditional KL identifies PMI up to an anchor gauge]\label{lem:conditional-gauge-rest}
Assume $p^+(x)=p(x)$. The population conditional-KL objective $\mcL_{\mathrm{cKL}}(s)=\E_{p(x)}\KL\!\left(p^+(\cdot\mid x)\,\|\,q_s(\cdot\mid x)\right)$ is minimized if and only if $s(x,x')=\log K^\star(x,x')+c(x)$ for some measurable function $c$, $p(x)$-almost everywhere.
\end{lemma}
\begin{proof}
    For fixed \(x\), the conditional KL is minimized exactly when \(q_S(\cdot|x)=p^+(\cdot|x)\). Since \(p^+(x'|x)=K^\star(x,x')p(x')\), equality with \eqref{eq:conditional-model} gives $\exp(S(x,x'))/Z_S(x)=K^\star(x,x')$,hence \(S(x,x')=\log K^\star(x,x')+\log Z_S(x)\). The converse is immediate.
\end{proof}
\noindent\textbf{Parameterization.}
For each choice of discrepancy and normalization, to obtain useful representations, we need to express the affinity coordinate as a function of parameterized encoders. This is the third design axis and allows for both \emph{symmetric} (identical encoders for both $x$ and $x'$) and \emph{asymmetric} (distinct encoders for $x$ and $x'$) factorizations of the density-ratio / PMI kernel. In particular, three standard choices appear throughout the SSL literature:
\begin{enumerate}[leftmargin=2em,topsep=0pt,itemsep=0pt]
    \item \emph{Dot Product:} $A_\Theta(x,x') = \langle \Phi_{\theta_1}(x),\Psi_{\theta_2}(x')\rangle$.
    \item \emph{Exponentiated Dot Product:} $A_\Theta(x,x') = \exp{ \left ( \langle \Phi_{\theta_1}(x), \Psi_{\theta_2}(x') \rangle/\tau \right ) }$.
    \item \emph{RBF Kernel:} $A_\Theta(x,x') = \exp{\left ( - \| \Phi_{\theta_1}(x) - \Psi_{\theta_2}(x') \|_2^2/\tau \right )}$.  
\end{enumerate}
Here $A_{\Theta}(x,x')$ denotes the general affinity which can take either of the coordinates $K_\Theta, \widetilde K_\Theta, S_\Theta, \nu_\Theta$ with $\Theta= (\theta_1, \theta_2)$, $\Phi_{\theta_1}(\cdot)$ and $\Psi_{\theta_2}(\cdot)$ are the two encoders, and $\tau>0$ is the \emph{temperature} hyperparameter. Although these coordinates are equivalent before approximation, combining them with different discrepancies and normalizations leads to materially different representations---a point we make precise in Section~\ref{sec:dpf} and demonstrate empirically in Section~\ref{sec: exp}.

\vspace{-0.05in}
\subsection{\texorpdfstring{$f$}{f}-divergences and conditional factorization}
\vspace{-0.05in}

The $f$-divergence with convex generator $f$, $f(1)=0$, is $D_f(P\|Q)=\E_Q[f(\dd P/\dd Q)]$. With $P=p^+=K^\star\mu$ and $Q=K\mu$,
\begin{equation}\label{eq:f-div-ratio-rest}
    D_f(p^+\|K\mu)=\E_\mu\!\left[K(x,x')\,f\!\left(K^\star(x,x')/K(x,x')\right)\right].
\end{equation}
A useful consequence of this representation, used both for InfoNCE and for the conditional-softmax variants of $f$-divergences, is the following.
\begin{lemma}[\(f\)-divergences factorize over shared marginals]
\label{lem:conditional-factorization-rest}
Let $P(x,x')=p(x)P(x'|x)$ and $Q(x,x')=p(x)Q(x'|x)$ share the same $x$-marginal. Then,
    \begin{equation}
        D_f(P\|Q)
        =
        \E_{p(x)}
        \left[
            D_f(P(\cdot|x)\|Q(\cdot|x))
        \right].
    \end{equation}
\end{lemma}
The Radon-Nikodym derivative is \(P(x'|x)/Q(x'|x)\). Conditioning on \(x\) in the definition of \(D_f\) gives the result.
For the special case of $f = -\log$, we recover the KL-divergence discrepancy $D_{KL}(Q \| P)$. Lemma~\ref{lem:conditional-factorization-rest} thus allows us to recover $S^*$ modulo anchor-dependent gauges for a strongly-convex $f$ with $f(1)=0$, by repeating the same anchor marginal $p(x)$, as in the case of conditional gauges.

\vspace{-0.05in}
\section{Common objectives as instantiations of the master objective}\label{sec:instantiations}
\vspace{-0.05in}

We now show that several familiar SSL and density-ratio objectives like InfoNCE, NWJ, KLIEP, (u)LSIF, SCL, and NT-Logistic arise from \eqref{eq:master-objective} by choosing an axis triple (discrepancy, parameterization, normalization). We highlight their target coordinate, since this is what Section~\ref{sec:dpf} attaches a geometry to.

\noindent\textbf{InfoNCE as conditional KL.}
With $\widetilde K_\theta=\exp(s_\theta/\tau)$, conditional normalization, and $d=\KL$, Lemma~\ref{lem:conditional-factorization-rest} reduces \eqref{eq:master-objective} to
\(\E_{p(x)}\KL\!\left(p^+(\cdot\mid x)\,\|\,q_\theta(\cdot\mid x)\right).\)
Replacing $Z_\theta(x)$ with its Monte Carlo estimate $\widehat Z_\theta(x)=\tfrac{1}{N}\bigl(\sum_{i=1}^{N-1}\exp(s_\theta(x,x_i^-)/\tau)+\exp(s_\theta(x,x^+)/\tau)\bigr)$, where $x_i^-\sim p$ are negative samples, and dropping constants gives the familiar objective
\begin{equation}
    \mcL_{\mathrm{InfoNCE}}
    =-\E\!\left[\log
        \frac{\exp(s_\theta(x,x^+)/\tau)}{\exp(s_\theta(x,x^+)/\tau)+\sum_{i=1}^{N-1}\exp(s_\theta(x,x_i^-)/\tau)}\right].
    \label{eq:InfoNCE}
\end{equation}
By Lemma~\ref{lem:conditional-gauge-rest}, the population optimum $s_\theta/\tau$ recovers $\log K^\star$ up to an anchor gauge.

\noindent \textbf{Posterior coordinate to score coordinate.}
With a sigmoid posterior $\sigma(\nu_\theta)$ and $d=\KL$, we obtain a surrogate binary classification objective, and model the pair distribution via logit $\nu_\theta(x,x')$ as $p_\theta^{\rm post.}(x,x') = \exp{\left ( \nu_\theta(x,x') \right )}\mu(x,x')$. Then, the master objective specializes to the well-known {\rm NT-Logistic} loss as described below. Concretely,~\citet{tosh2021contrastive} argue that the population level loss function (where $\sigma(x) = 1/(1+e^{-x})$ is the sigmoid function):
\begin{equation}\label{eq:NT-Logistic}
    \mcL_{\rm NT-Logistic}(\eta) \vcentcolon = \E_{p^+(x,x')} \left [ -\log \left (\sigma \left (\nu(x,x') \right ) \right ) \right ] + \E_{\mu(x,x')} \left [ -\log \left ( \sigma \left ( - \nu(x,x') \right ) \right ) \right ]
\end{equation} minimizes at the Bayes optimal classifier when $\sigma(\nu^*) = \Pr[Y=1|x,x'] = \eta^*(x,x')$. Setting $\pi=1/2$ in~\eqref{eq:posterior-coordinate-main}, we get the optimal score-form affinity:
\begin{equation}\label{eq:NT-Logistic-Optimal-Critic}
    \nu^*(x,x') = \log \frac{\eta^*(x,x')}{1-\eta^*(x,x')} = \log K^\star(x,x') = S^*(x,x'),
\end{equation}

\noindent \textbf{Donsker--Varadhan and NWJ from conditional gauges}
 \citet{poole2019variational} show a variational lower bound on the mutual information $I(X;X') \ge h(X')+\E_{p^+(x,x')}\log q(x'\mid x)$ where the equality is achieved if and only if the conditional normalized gauge coordinate $q(x'\mid x) \equiv p^+(x'\mid x)$. Substituting~\eqref{eq:conditional-model} into the above lower bound, we have:
\begin{equation}\label{eq:Donsker-Varadhan}
     I(X;X') \ge \E_{p^+}\left [ s_\theta(x,x') \right ] - \E_p\left [ \log Z_\theta(x) \right ] \ge \E_{p^+}\left [ s_\theta(x,x') \right ] - \log \E_\mu \left [ \exp{(s_\theta(x,x'))}\right ],
 \end{equation}
 where the second inequality follows by substituting $Z_S(x)$ from~\eqref{eq:conditional-model} and Jensen's inequality on concave function $\log$.
 Note that the right-hand side of the above is the bound of~\citet{Donsker1975AsymptoticEO}.

Apart from the above \emph{unnormalized} bound, we can also get another unnormalized lower bound on the mutual information using the inequality $\frac{z}{a} \ge 1 + \log\frac{z}{a}$ using the above conditional gauge as follows :
\begin{align*}
    I(X;X') &\ge \E_{p^+(x,x')}\left [ \log \frac{q_\theta(x'\mid x)}{p(x')} \right ] = \E_{p^+(x,x')}s_\theta(x,x') - \E_{p(x)} \left [ \log Z_\theta(x) \right ]\\
    &\ge \E_{p^+(x,x')}s_\theta(x,x') + 1 - \E_{p(x)}\log a_\theta(x) - \E_{p(x)}\left [ \frac{Z_\theta(x)}{a_\theta(x)} \right ],
\end{align*}
setting $a_\theta(x) \equiv e$ in the above, we obtain the unnormalized lower bound:
\begin{equation}\label{eq:INWJ}
    I(X;X') \ge \E_{p^+(x,x')} \left [ s_\theta(x,x') \right ] - \frac{1}{e}\E_{\mu(x,x')}\left [ \exp{(s_\theta(x,x'))} \right ],
\end{equation}
which is the $I_{NWJ}$ bound from~\citet{nguyen2010estimating}. Now the above bound is maximized when both $Z_\theta(x) = e$, and $q_\theta(\cdot \mid x) \equiv p^+(\cdot \mid x)$ hold simultaneously $~\forall x \in \X$. By Lemma~\ref{lem:conditional-gauge-rest}, the latter holds only when $s_\theta(x,x') = \log K^\star(x,x') + \log Z_\theta(x)$. This combined with $Z_\theta(x) = e$ implies, the optimal critic for the $I_{\rm NWJ}$ objective given by RHS of~\eqref{eq:INWJ} is $S^*(x,x') + 1$.

\noindent \textbf{Constrained normalization.}
Alternatively, some objectives work directly with the \emph{unnormalized} $s_{\theta}$ and introduce normalization through a Lagrange dual or a contrastive penalty; corresponding to the score coordinate above. 
Examples of it include the KLIEP~\citep{sugiyama2008directkliep} objective:
\begin{equation}\label{eq:KLIEP Lagrangian}
    \mcL_{\rm KLIEP}(\theta) = -\E_{p^+(x,x')}\left [ \log K_\theta(x,x') \right ] + \lambda \left ( \E_\mu K_\theta(x,x') - 1 \right )^2
\end{equation} 
which uses $d=\KL$ and a Lagrangian with a square penalty with regularization hyperparameter $\lambda>0$ term soft-forcing the normalization constraint.
Another popular method LSIF~\citep{kanamori2009least}, uses $d$ as the square loss with the same normalization constraint. The unconstrained version of it uses a Lagrangian again, with a square penalty as well as a weight decay term to get the (u)LSIF~\citep{kanamori2009least} objective as follows:
\begin{equation}\label{eq:uLSIF objective}
    \mcL_{\rm uLSIF}(\theta) = \frac{1}{2}\E_\mu \left [ K_\theta^2(x,x') \right ] - \E_{p^+}\left [ K_\theta(x,x') \right ] + \lambda \|\theta\|^2 + \nu \left ( \E_\mu K_\theta(x,x') - 1 \right )^2,
\end{equation}
with regularization hyperparameters $\lambda, \nu > 0$ and the weight decay term $\|\theta\|^2$, on model parameters $\theta$, could be either the $\ell_1$ or $\ell_2$ norm. We also note that the \emph{spectral contrastive loss} (SCL) introduced in~\citep{haochen2021provable} is given:
\begin{equation}\label{eq:SCL objective}
    \mcL_{\rm SCL}(\theta) \vcentcolon = -2\E_{p^+}\left [ K_\theta(x,x') \right ] + \E_\mu \left [ K_\theta^2(x,x') \right ],
\end{equation}
is the same as the above (u)LSIF objective~\eqref{eq:uLSIF objective} (multiplied by a factor of two) without the constraint and weight decay terms \ie when $\lambda , \nu =0$. Further, we also observe that the SCL objective of~\eqref{eq:SCL objective} is the same as (up to an additive constant)
$$\int_x\int_{x'} \Big( \frac{p^+(x,x')}{\sqrt{p(x)p(x')}} -\sqrt{p(x)p(x')}K_\theta(x,x')\Big)^2 \ dx \ dx',$$
so it is a case of an unconstrained, unnormalized ratio coordinate with a square-loss discrepancy.

\noindent \textbf{The squared-error baseline: why do eigenfunctions appear.}
Let \(A\in L^2(\mu)\) be the affinity and define the Hilbert-Schmidt operator $(T_Ag)(x)=\E_{p(x')}[A(x,x')g(x')]$.
Define the rank-\(r\) two-map approximation class as
\begin{equation}
    \mathcal B_r
    =
    \left\{
        B_{\Phi,\Psi}(x,x')=\langle \Phi(x),\Psi(x')\rangle:
        \Phi,\Psi:\X\to\R^r
    \right\}.
\end{equation}
The Schmidt~\citep{schmidt1907theorie} and Eckart--Young~\citep{eckart1936approximation,mirsky1960symmetric} theorems state the following:
\begin{proposition}[Eckart--Young for pair kernels~\citep{schmidt1907theorie,eckart1936approximation,mirsky1960symmetric}]
    \label{prop:eckart-young-rest}
    If $A$ has singular expansion $A(x,x')=\sum_{j\ge 1}\sigma_j u_j(x)v_j(x')$ with $\sigma_1\ge\sigma_2\ge\cdots\ge 0$, then $\inf_{B\in\mathcal{B}_r}\E_\mu[(A-B)^2]=\sum_{j>r}\sigma_j^2$, is attained by $A_r(x,x')=\sum_{j=1}^r\sigma_j u_j(x)v_j(x')$. If $A$ is symmetric(self-adjoint) positive semidefinite, this optimizer can be written as a one-map factorization, \ie   $A_r(x,x')=\langle\Phi_r(x),\Phi_r(x')\rangle$ with $\Phi_r=(\sqrt{\lambda_1}\psi_1,\ldots,\sqrt{\lambda_r}\psi_r)$.
\end{proposition}
    
\begin{remark}[Dot products impose a PSD constraint] 
A one-map Euclidean score \(\langle \Phi(x),\Phi(x')\rangle\) is positive semidefinite. PMI-like targets can be indefinite. 
This modeling issue is separate from the main geometric point: eigenfunctions are selected by squared-error geometry.
\end{remark}

\vspace{-0.05in}
\section{Divergence principal functions and local curvature theory}\label{sec:dpf}
\vspace{-0.05in}

We now define the loss-consistent generalization. The target affinity \(A^\star\) may be \(K^\star\), \(S^\star=\log K^\star\), a conditional score, or a posterior log-odds coordinate. The discrepancy \(d\) should be chosen in the same coordinate as the approximation.

\begin{definition}[Divergence principal functions]
\label{def:dpf-rest}
Fix a target affinity $A^\star:\X\times\X\to\R$ and a pointwise discrepancy $d:\R\times\R\to\R_+$ with $d(a,b)=0\Leftrightarrow a=b$. The order-$r$ two-map \emph{DPF} problem is
\begin{equation}
    \inf_{\Phi,\Psi:\X\to\R^r}
    J_d(\Phi,\Psi)
    =\E_\mu\!\left[d\!\left(A^\star(x,x'),\,\langle \Phi(x),\Psi(x')\rangle\right)\right].
    \label{eq:dpf-two-map-rest}
\end{equation}
Any optimizer is an order-$r$ set of divergence principal functions for $(A^\star,d)$. The symmetric one-map version imposes $\Psi=\Phi$.
\end{definition}
When $d(a,b)=(a-b)^2$, Definition~\ref{def:dpf-rest} reduces to Proposition~\ref{prop:eckart-young-rest} and recovers a top-$r$ singular- (or eigen-) basis. Common pointwise discrepancies include the squared loss $d_2(a,b)=(a-b)^2$, the KL-type Bregman $d_{\KL}(a,b)=a\log(a/b)-a+b$, and Hellinger $d_{\mathrm{Hell}}(a,b)=(\sqrt a-\sqrt b)^2$ (the latter two require $a,b>0$). The target coordinate and the discrepancy must be chosen consistently: conditional KL and proper losses are most natural in score/posterior coordinates with exponentiated or RBF parameterizations, while the squared loss pairs naturally with the ratio coordinate and a dot-product parameterization. This general framework of divergence principal functions (DPF) captures how the discrepancy axis determines which low-rank factors become principal among the instantiations in section~\ref{sec:instantiations}. 

\vspace{-0.05in}
\subsection{Local curvature induces a weighted spectral problem}
\label{sec:curvature-thm}
\vspace{-0.05in}

We now explore the effect of local curvature of the geometry induced by our choice of discrepancy $d$ at affinity on the learned factorization (representations).

\begin{theorem}[Second-order DPF reduction]
\label{thm:second-order-rest}
Assume that, for each fixed $a$, $b\mapsto d(a,b)$ is continuously differentiable (w.r.t. $b$) three times near $a$, with $d(a,a)=0$ and $\partial_b d(a,b)|_{b=a}=0$. Define the curvature
\(w_d(a)=\partial_b^2 d(a,b)|_{b=a}.\)
Let $B(x,x')=\langle\Phi(x),\Psi(x')\rangle$ and $e(x,x')=B(x,x')-A^\star(x,x')$. If $|\partial_b^3 d(a,b)|\le L$ along the segment between $A^\star$ and $B$, then
\begin{equation}
\Big|
    J_d(B)
    -
    \tfrac12\,\E_\mu\!\left[w_d(A^\star(x,x'))\,e(x,x')^2\right]
\Big|
\leq \frac{L}{6}\,\E_\mu\big[|e(x,x')|^3\big].
\end{equation}
\end{theorem}
\begin{proof}
    Writing 3rd order Taylor of \(d(a,b)\) in \(b\) around \(b=a\), the zeroth and first order terms vanish by assumptions, the second term gives the displayed quadratic form, and the third-order error remainder can be upper bounded and integrated to the stated RHS bound.
\end{proof}
We observe that when the curvature weight $w_d$ at the true affinity $A^*$ remains nearly constant for all positive-pairs $(x,x')$, and if the third order error bound is sufficiently small, then Corollary~\ref {cor:spectral-recovery} below implies that a square-error discrepancy is a good second order approximation of the original discrepancy and the DPFs would reduce to eigen/singular-basis. This is also demonstrated by the Legendre \emph{point-wise pair kernel} (PPK) experiments in Appendix~\ref{app:legendre-details}.

\begin{corollary}[Constant curvature recovers eigenfunctions]\label{cor:spectral-recovery}
If $w_d(A^\star(x,x'))$ is (approximately) constant on the relevant pairs, the leading-order DPF problem is equivalent to ordinary $L^2(\mu)$ spectral approximation of $A^\star$.
\end{corollary}
We also observe that the below separability condition on the local curvature weights at the affinity implies that the DPFs span a basis of the top-$r$ singular-space of the affinity.
\begin{corollary}[Separable weights yield a reweighted SVD]
\label{cor:separable}
If $w_d(A^\star(x,x'))=a(x)b(x')$ with $a,b>0$, the local DPF problem is equivalent to the unweighted problem $\inf_{\tilde{\Phi},\tilde{\Psi}} \mathbb{E}_{\mu} [(\tilde{A}(x, x') - \langle\tilde{\Phi}(x), \tilde{\Psi}(x')\rangle)^2]$ for the rescaled affinity $\widetilde A(x,x')=\sqrt{a(x)}\,A^\star(x,x')\,\sqrt{b(x')}$, and yield an singular/eigen-basis of the rescaled affinity.
\end{corollary}
The result follows from substituting $a(x)b(x')\big(A^\star-\langle\Phi,\Psi\rangle\big)^2
=
\big(\sqrt a\,A^\star\sqrt b-\langle \sqrt a\,\Phi,\sqrt b\,\Psi\rangle\big)^2$ and using Proposition~\ref{prop:eckart-young-rest}.

The choice of coordinate system and discrepancy fundamentally alter the local geometry. In the next subsections and Appendix~\ref{app:proofs}, we analytically compute the closed form of local curvature weights for some commonly used discrepancies and coordinates. These curvature weights imply that: ratio fitting emphasizes relative errors in low-affinity regions; classification-based objectives like NCE saturate high density ratios through the posterior link, leading to ``bounded'' geometries; and, direct ratio or score fitting can be highly sensitive to extreme affinity values.  

\subsection{\texorpdfstring{$f$-divergences in ratio vs.\ score coordinates}{f-divergences in ratio vs. score coordinates}}
\label{sec:f-curvature}

The cleanest and most actionable instance of the curvature theorem is for $f$-divergences, where the same divergence picks different weights depending on which coordinate carries the rank constraint.

\begin{restatable}[Local geometry of smooth $f$-divergences in ratio coordinates]{theorem}{fratiomain}
\label{thm:f-ratio-main}
Let $P^\star=K^\star\mu$, $P_K=K\mu$, $K^\star,K>0$, and $f$ be three times continuously differentiable near $1$ with $f(1)=f'(1)=0$, $f''(1)>0$. If $|K-K^\star|\le \rho K^\star$ for some $0<\rho<1$, then
\begin{equation}
    D_f(P^\star\|P_K)
    \;=\;
    \frac{f''(1)}{2}\,\E_\mu\!\left[\frac{(K-K^\star)^2}{K^\star}\right]
    \;+\; O\!\Bigl(\E_\mu\!\bigl[\frac{|K-K^\star|^3}{(K^\star)^2}\bigr]\Bigr).
\end{equation}
Thus, ratio-coordinate \(f\)-divergence fitting is locally weighted by \(1/K^\star\).
\end{restatable}

\begin{restatable}[Local geometry of smooth $f$-divergences in score coordinates]{theorem}{fscoremain}
\label{thm:f-score-main}
Let $S^\star=\log K^\star$, $S=\log K$, $\varepsilon=S-S^\star$. Under the same smoothness assumptions as Theorem~\ref{thm:f-ratio-main}, if $|\varepsilon|\le\rho$, then
\begin{equation}
    D_f(P^\star\|P_K)
    \;=\;
    \frac{f''(1)}{2}\,\E_\mu\!\left[K^\star\,(S-S^\star)^2\right]
    \;+\; O\!\Bigl(\E_\mu\!\bigl[K^\star\,|S-S^\star|^3\bigr]\Bigr).
\end{equation}
Thus, score-coordinate \(f\)-divergence fitting is locally weighted by $K^\star$, equivalently by the positive-pair distribution $p^+$.
\end{restatable}
Proofs of Theorems~\ref{thm:f-ratio-main}--\ref{thm:f-score-main} are short Taylor expansions, which are given in Appendix~\ref{app:proofs}.

\begin{corollary}[Coordinate mismatch]\label{cor:coordinate-mismatch-main}
    For the same smooth \(f\)-divergence, ratio fitting locally weights errors by \(1/K^\star\), while score fitting locally weights errors by \(K^\star\). Therefore, factorizing \(K^\star\) and factorizing \(\log K^\star\) are geometrically different low-rank problems.
\end{corollary}

\section{Experiments}
\label{sec: exp}
\label{sec:experiments}

We empirically investigate how the choice of discrepancy and
parameterization influences the low-rank representations learned
from a positive-pair affinity. Our experiments address two central
questions: (i) When do different objectives recover distinct
principal functions of the same affinity? (ii) Under what conditions
do different objectives recover approximately the same representations?

To investigate these questions, we consider two complementary
synthetic settings designed to isolate the role of divergence-induced
curvature. The first constructs an anisotropic kernel with broad and
localized components, creating variation in the curvature weights
and allowing us to examine how different objectives prioritize
competing affinities. The second considers a Mercer-product kernel
with smoothly decaying eigenvalues and nearly constant curvature
weights, a regime in which the theory predicts approximate agreement
across objectives. Additional
details and ablations for the synthetic experiments are present in
Appendices~\ref{app:syn-broad-sharp-details}
and~\ref{app:legendre-details}. We also report complementary real-world
tabular data evaluations in Appendix~\ref{app:real-data}.

\subsection{Different geometries recover different principal functions}
\label{sec:anisotropic_experiment}

\paragraph{Experimental setup.}
Let $\mathcal{X}=\{1,\ldots,n\}$, with $n=200$, and let
$\mu=p\otimes p$ be uniform over
$\mathcal{X}\times\mathcal{X}$. We construct the target affinity
\begin{equation}
    K^\star \propto
    \mathbf{1}\mathbf{1}^{\top}
    + \alpha uu^{\top}
    + \beta vv^{\top},
    \qquad
    \alpha=0.5,\quad \beta=20,
    \label{eq:anisotropic_kernel}
\end{equation}
where $u,v\in\mathbb{R}^n$ are Gaussian-shaped vectors.
The broad component $u$ is centered at $n/2$ with bandwidth
$\sigma_u=n/3$, while the localized component $v$ is centered
at $n/4$ with bandwidth $\sigma_v=8$. We normalize the kernel
such that $\mathbb{E}_{\mu}[K^\star]=1$.

This construction separates two regions of the affinity: a
broad, relatively low-affinity region associated with $u$,
and a localized, high-affinity region associated with $v$.
As a result, the curvature weights $1/K^\star$ and
$K^\star$ emphasize different regions. This allows us to
test whether different effective curvature weights favor
the broad or localized component under the rank-one constraint.

For each objective, we learn a rank-one encoder
$\Phi\in\mathbb{R}^n$, with score
$S_\theta(i,j)=\Phi_i\Phi_j$. We use an identity
parameterization for uLSIF, an exponential parameterization
for NWJ, InfoNCE, NT-Logistic, Hellinger, and KLIEP, and
a softplus parameterization for the NWJ ablation. All models
are optimized using Adam for 4,000 steps with learning
rate $0.05$ and temperature $\tau=1$. We measure recovery
using the absolute cosine similarity between the learned
factor and each reference component.

\paragraph{Results: Coordinate-dependent recovery.}
Table~\ref{tab:anisotropic_recovery} shows a clear
separation between the recovered factors. uLSIF, which
directly approximates the density ratio using a squared-error
objective, aligns strongly with the broad component $u$,
achieving a cosine similarity of $0.958$. In contrast,
InfoNCE, NT-Logistic, Hellinger, and KLIEP recover the
localized component $v$, with cosine similarities between
$0.996$ and $0.997$.

\begin{table}[H]
    \centering
    \caption{
        Absolute cosine similarity between the learned rank-one
        factor and the broad ($u$) and localized ($v$)
        components of the anisotropic kernel.
    }
    \label{tab:anisotropic_recovery}
    \small
    \setlength{\tabcolsep}{8pt}
    \begin{tabular}{lcc}
        \toprule
        Objective &
        $|\cos(\Phi_d^\star,u)|$ &
        $|\cos(\Phi_d^\star,v)|$ \\
        \midrule
        uLSIF        & \textbf{0.958} & 0.411 \\
        NWJ          & 0.337 & \textbf{0.996} \\
        NWJ-softplus & \textbf{0.954} & 0.482 \\
        InfoNCE      & 0.392 & \textbf{0.997} \\
        NT-Logistic  & 0.337 & \textbf{0.996} \\
        Hellinger    & 0.337 & \textbf{0.996} \\
        KLIEP        & 0.392 & \textbf{0.997} \\
        \bottomrule
    \end{tabular}
\end{table}

These results demonstrate the central prediction of the DPF
framework: different objectives need not recover the same
principal factor, even when they are trained against the
same positive-pair affinity.

\paragraph{Parameterization changes the effective geometry.}
An interesting exception to the naive ratio-versus-score
classification is NWJ. Although its native ratio-coordinate
curvature is proportional to $1/K^\star$, NWJ recovers the
localized component $v$, similarly to the score-coordinate
objectives.

This occurs because NWJ is implemented using
the exponential parameterization
$K_\theta=\exp(S_\theta)$. The rank-one constraint is
therefore imposed on the score $S_\theta$, rather than
directly on the affinity $K_\theta$. The exponential change
of coordinates transforms NWJ's local curvature weight from
$1/K^\star$ to $K^\star$, as predicted by
Theorem~\ref{thm:f-score-main} and derived in
Appendix~\ref{app:syn-broad-sharp-details}.

To examine the influence of parameterization, we repeat
the NWJ experiment with
$K_\theta=\operatorname{softplus}(S_\theta)$. Under this
parameterization, NWJ instead aligns with the broad
component $u$, achieving a cosine similarity of $0.954$.
This demonstrates that the effective geometry
depends not only on the divergence but also on the
parameterization through which the low-rank constraint
is imposed. Further analysis is provided in
Appendix~\ref{app:syn-broad-sharp-details}.

\subsection{When do different objectives recover the same representations?}
\label{sec:mercer_experiment}

The preceding experiment demonstrates that different
objectives can select substantially different factors
when the target affinity has strongly varying curvature
weights. We now investigate the complementary regime
suggested by Corollary~\ref{cor:spectral-recovery}: when the
curvature weights vary little, the local approximation
problems approach ordinary spectral factorization and may
recover similar representations across objectives.

\paragraph{Experimental setup.}
Let $p$ be the uniform probability distribution on
$\mathcal{X}=[-1,1]$ and $\mu=p\otimes p$. We consider a
Mercer-product kernel constructed from the Legendre
eigenfunctions $\varphi_i(x)=\sqrt{2i+1}\,P_i(x)$, which
are orthonormal in $L^2(p)$, with $\varphi_0=1$:
\begin{equation}
    K^\star(x,x')
    =
    1+\sum_{i=1}^{r_K-1}
    \lambda_i\varphi_i(x)\varphi_i(x'),
    \qquad
    \lambda_i
    =
    \frac{e^{-\gamma i}}
    {\sum_{j=1}^{r_K-1}(2j+1)e^{-\gamma j}},
    \label{eq:mercer_kernel}
\end{equation}
with $r_K=8$, $\gamma=0.5$, and $\lambda_0=1$. This
normalization ensures that $K^\star$ is nonnegative, has
unit mean under $\mu$, and preserves the uniform marginals.
The nonconstant eigenvalues decay geometrically, with
$\lambda_i/\lambda_{i+1}=e^{0.5}\approx1.65$ for $i\geq1$.

We train an MLP encoder
$\Phi:\mathcal{X}\rightarrow\mathbb{R}^5$,
with four hidden layers of width 128, for $10^5$
Adam steps under six objectives: SCL, NWJ, InfoNCE,
NT-Logistic, Hellinger, and KLIEP. SCL directly
parameterizes $K_\theta=\langle\Phi,\Phi'\rangle/\tau$;
the other objectives use the exponential parameterization
$K_\theta=\exp(\langle\Phi,\Phi'\rangle/\tau)$, with $\tau=1$.

We aim to recover the first four nonconstant eigenfunctions
$\{\varphi_1,\ldots,\varphi_4\}$, with an additional embedding
dimension accommodating the constant mode. We extract individual
functions through feature-space rotations and Hungarian matching,
following \citet{varici2025eigenfunction}. The objective-specific
rotations are detailed in Appendix~\ref{app:legendre-details}.

Unlike the anisotropic experiment in
Section~\ref{sec:anisotropic_experiment}, the curvature weights
here vary little across most input pairs (empirical coefficient
of variation $\leq 0.09$; Table~\ref{tab:syn-legendre-weights}).
By Theorem~\ref{thm:second-order-rest}, this makes the local
approximation closer to ordinary spectral factorization in
the coordinate constrained by the encoder. Moreover,
$K^\star$ is typically close to $1$, so
$\log K^\star \approx K^\star-1$, making the nonconstant
structures in ratio and score coordinates similar. Together
with the eigenvalue separation, these observations help
explain the similar empirical recovery across objectives.

\paragraph{Results: Approximate loss-invariance.}
Table~\ref{tab:mercer_recovery} reports the mean squared
$L^2(p)$ recovery error of the matched eigenfunctions.
All four objectives with tabulated quantitative results
achieve an average error below $0.04$, despite optimizing
different discrepancies. The largest individual error is
$0.112$, occurring for the fourth eigenfunction under NWJ.

\begin{table}[t]
    \centering
    \caption{
        Hungarian-matched $L^2(p)$ recovery errors for
        the first four nonconstant Legendre eigenfunctions.
        The encoder dimension is five.
    }
    \label{tab:mercer_recovery}
    \small
    \setlength{\tabcolsep}{7pt}
    \begin{tabular}{lccccc}
        \toprule
        Objective &
        Avg. MSE &
        $\mathrm{MSE}_1$ &
        $\mathrm{MSE}_2$ &
        $\mathrm{MSE}_3$ &
        $\mathrm{MSE}_4$ \\
        \midrule
        SCL &
        0.017 & 0.004 & 0.014 & 0.027 & 0.023 \\
        NWJ &
        0.038 & 0.012 & 0.018 & 0.008 & 0.112 \\
        InfoNCE &
        0.036 & 0.012 & 0.013 & 0.008 & 0.109 \\
        NT-Logistic &
        0.033 & 0.012 & 0.013 & 0.017 & 0.091 \\
        \bottomrule
    \end{tabular}
\end{table}

The recovered eigenfunctions are additionally visualized
in Appendix~\ref{app:legendre-details}, including results for
Hellinger and KLIEP. The similar recovered functions are
consistent with approximate loss-invariance in this setting,
although the agreement is not exact for every objective
and eigenfunction. Taken together, Sections~\ref{sec:anisotropic_experiment}
and~\ref{sec:mercer_experiment} illustrate two
complementary regimes of divergence principal functions.
When the induced curvature weights emphasize substantially
different regions of the target affinity, the learned
low-rank factors can differ. When these weights are
nearly constant, the resulting representations can instead
approach a common spectral solution. Thus, the effect of
the divergence geometry depends on both the training
objective and the structure of the underlying affinity.

\section{Discussion}\label{sec:discussion}

We introduced \emph{divergence principal functions} (DPFs), a loss-consistent generalization of eigenfunctions for low-rank positive-pair affinities. What counts as a ``principal'' low-rank factor of an affinity is not intrinsic to the affinity as it also depends on the discrepancy, parameterization, and normalization used to approximate it. Under this decomposition, InfoNCE~\cite{oord2018representation} is a conditional-KL objective with per-anchor normalization; NCE~\citep{gutmann2010nce,gutmann2012nce} is a proper-loss classification objective estimating posterior odds; KLIEP~\citep{sugiyama2008directkliep} is global-KL ratio fitting with normalization constraints; LSIF~\citep{kanamori2009least} is squared-error ratio fitting with normalization constraints; NWJ~\citep{nguyen2010estimating} is a variational lower bound on MI; and IPM-based objectives~\citep{gretton2012kernel,arjovsky2017wasserstein} are moment-matching geometries over pair distributions. So, the resulting representations also differ in the geometry of the loss-consistent factorization. This explains why objectives targeting the same positive-pair distribution can nevertheless select different finite-dimensional representations. The synthetic experiments illustrate both sides of this theory since the losses can disagree when their curvature weights emphasize different regions of the affinity, but they can also agree when the target structure is invariant across the induced geometries. The NWJ illustrates that although KL has ratio-coordinate curvature, an exponential score parameterization imposes the rank constraint on \(\log K_\theta\), yielding score-coordinate behavior, thereby demonstarting the effect of our parameterization choice.
    
\noindent\textbf{Limitations.} Our curvature theory is local and second-order; global DPF objectives can be nonconvex, and finite-sample or optimization effects may deviate from the predicted geometry. The one-map dot-product model also imposes a PSD constraint, whereas general pairwise density ratios could be indefinite. Finally, several commonly used non-contrastive SSL methods, including BYOL~\citep{grill2020byol}, Barlow Twins~\citep{zbontar2021barlow}, and JEPA~\citep{assran2023self}, are not yet covered, and we do not yet provide statistical-efficiency or downstream-task guarantees for DPF representations.
    
\noindent\textbf{Outlook.} The main practical implication is that representation extraction should be geometry-aware. One should identify the geometry induced by the training objective and solve the corresponding loss-consistent factorization problem. Developing algorithms for these weighted spectral problems, extending the framework to non-contrastive SSL and IPM-based objectives, and testing the resulting predictions in large-scale vision and language pretraining are natural next steps.

\begin{ack}
We thank [people] for helpful discussions.

\textbf{Funding.} We acknowledge the support of AFRL and DARPA via FA8750-23-2-1015, ONR via N00014-23-1-2368, and NSF via IIS-1909816.

\textbf{Competing interests.} The authors declare no competing interests.
\end{ack}
\vspace{-0.05in}

\bibliographystyle{unsrtnat}
\bibliography{references_clean}


\newpage

\appendix

\section{Further results on local theory}
\label{app:proofs}

\subsection{\texorpdfstring{$f$-divergence geometry in ratio coordinates}{f-divergence geometry in ratio coordinates}}

\fratiomain*
\begin{proof}
Write \(K=K^\star(1+r)\), \(r=(K-K^\star)/K^\star\). Then
\[
    D_f(P^\star\|P_K)
    =
    \E_\mu\left[
        K^\star(1+r)f((1+r)^{-1})
    \right].
\]
Expanding \((1+r)f((1+r)^{-1})\) at \(r=0\) gives
\[
    (1+r)f((1+r)^{-1})
    =
    \frac{f''(1)}{2}r^2+O_{f,\rho}(|r|^3).
\]
Multiplying by \(K^\star\) and integrating proves the claim.
\end{proof}

\subsection{\texorpdfstring{$f$}{f}-divergence geometry in log-affinity coordinates}

\fscoremain*
\begin{proof}
Since \(K=K^\star e^\varepsilon\),
\[
    D_f(P^\star\|P_K)
    =
    \E_\mu\left[
        K^\star e^\varepsilon f(e^{-\varepsilon})
    \right].
\]
Expanding \(e^\varepsilon f(e^{-\varepsilon})\) around \(\varepsilon=0\) gives
\[
    e^\varepsilon f(e^{-\varepsilon})
    =
    \frac{f''(1)}{2}\varepsilon^2+O_{f,\rho}(|\varepsilon|^3).
\]
Integrating against \(K^\star\mu\) gives the result.
\end{proof}

\begin{corollary}[Coordinate mismatch]
\label{cor:coordinate-mismatch-rest}
For the same smooth \(f\)-divergence, ratio fitting locally weights errors by \(1/K^\star\), while score fitting locally weights errors by \(K^\star\). Therefore factorizing \(K^\star\) and factorizing \(\log K^\star\) are geometrically different low-rank problems.
\end{corollary}

\subsection{Conditional KL and InfoNCE geometry}

\begin{theorem}[Local geometry of conditional KL]
\label{thm:conditional-fisher-rest}
Let \(S^\star\) be an optimum representative from Lemma~\ref{lem:conditional-gauge-rest}. For \(S_\epsilon=S^\star+\epsilon h\),
\begin{equation}
    \mathcal L_{\mathrm{cKL}}(S_\epsilon)
    -
    \mathcal L_{\mathrm{cKL}}(S^\star)
    =
    \frac{\epsilon^2}{2}
    \E_{p(x)}
    \left[
        \Var_{x'\sim p^+(\cdot|x)}(h(x,x'))
    \right]
    +
    O(\epsilon^3).
\end{equation}
If the gauge is fixed by \(\E_{p^+(x'|x)}[h(x,x')]=0\), the quadratic term is
\begin{equation}
    \frac{\epsilon^2}{2}\E_{p^+}[h(x,x')^2]
    =
    \frac{\epsilon^2}{2}\E_\mu[K^\star(x,x')h(x,x')^2].
\end{equation}
\end{theorem}

\begin{proof}
For fixed \(x\), the conditional KL differs from
\[
    -\E_{p^+(x'|x)}[S(x,x')]+\log Z_S(x)
\]
by constants independent of \(S\). The first derivative at \(S^\star\) vanishes because \(q_{S^\star}=p^+(\cdot|x)\). The second derivative of \(\log Z_{S^\star+\epsilon h}(x)\) is the variance of \(h(x,\cdot)\) under \(p^+(\cdot|x)\). Integrating over \(x\) gives the claim.
\end{proof}

The null directions of this metric are precisely the anchor gauges \(h(x,x')=c(x)\). Thus, InfoNCE geometry is positive-pair score weighting after quotienting out anchor-dependent constants.

\subsection{Proper-loss and NCE geometry}

\begin{theorem}[Classification losses induce posterior-score weights]
\label{thm:proper-loss-rest}
Let \(P=K^\star\mu\), \(Q=\mu\), and mix them with class prior \(\pi\). Define
\[
    D(a)=\pi a+1-\pi,
    \qquad
    \eta(a)=\frac{\pi a}{\pi a+1-\pi}.
\]
Let \(\ell(y,\widehat\eta)\) be a twice differentiable strictly proper binary loss, and define
\[
    L_\eta(\widehat\eta)=
    \eta\ell(1,\widehat\eta)+(1-\eta)\ell(0,\widehat\eta),
    \qquad
    \lambda(\eta)=
    \partial_{\widehat\eta}^2L_\eta(\widehat\eta)|_{\widehat\eta=\eta}.
\]
With logit score \(s\), \(\widehat\eta_s=\sigma(s)\), and Bayes score
\[
    s^\star(z)=\log K^\star(z)+\log\frac{\pi}{1-\pi},
\]
the excess risk for \(s=s^\star+\epsilon h\) satisfies
\begin{equation}
    R_\ell(s)-R_\ell(s^\star)
    =
    \frac{\epsilon^2}{2}
    \E_\mu[W_\ell(K^\star)h^2]
    +O\!\left(\epsilon^3\E_\mu[D(K^\star)|h|^3]\right),
\end{equation}
where
\begin{equation}
    W_\ell(a)
    =
    D(a)\lambda(\eta(a))[\eta(a)(1-\eta(a))]^2.
\end{equation}
For log loss,
\begin{equation}
    W_{\log}(a)=\frac{\pi(1-\pi)a}{\pi a+1-\pi},
\end{equation}
and for Brier loss,
\begin{equation}
    W_{\mathrm{Brier}}(a)
    =
    \frac{2\pi^2(1-\pi)^2a^2}{(\pi a+1-\pi)^3}.
\end{equation}
In the balanced case \(\pi=1/2\),
\begin{equation}
    W_{\log}(a)=\frac{a}{2(1+a)},
    \qquad
    W_{\mathrm{Brier}}(a)=\frac{a^2}{(1+a)^3}.
\end{equation}
\end{theorem}

\begin{proof}
The mixture marginal density with respect to \(\mu\) is \(D(K^\star)\). Conditional on \(Z=z\), the excess risk is
\[
    L_{\eta^\star(z)}(\widehat\eta_s(z))-L_{\eta^\star(z)}(\eta^\star(z)).
\]
Taylor expansion gives
\[
    \frac12\lambda(\eta^\star)(\widehat\eta_s-\eta^\star)^2
    +O(|\widehat\eta_s-\eta^\star|^3).
\]
Since \(\sigma'(s^\star)=\eta^\star(1-\eta^\star)\), the leading perturbation is
\[
    \widehat\eta_s-\eta^\star
    =
    \epsilon\eta^\star(1-\eta^\star)h+O(\epsilon^2h^2).
\]
Multiplying by the mixture density and integrating yields \(W_\ell\). The log-loss and Brier formulas follow from \(\lambda_{\log}(\eta)=1/[\eta(1-\eta)]\) and \(\lambda_{\mathrm{Brier}}(\eta)=2\).
\end{proof}

This theorem turns NCE-style objectives into explicit DPF geometries. For balanced log-loss NCE, high ratios are saturated through \(a/[2(1+a)]\), while direct score-coordinate KL uses a weight proportional to \(a\).

\subsection{Instantiations: objectives as factorization geometries}
\label{sec:instantiations_geometry}

The above results can now be summarized as a map from objectives to representation geometries as detailed in Table~\ref{tab:geometry-map-rest}. We briefly summarize the representation geometries for some of the common instantiations below.

\begin{table}[t]
\centering
\footnotesize
\renewcommand{\arraystretch}{1.2}
\setlength{\tabcolsep}{4pt}
\caption{Common objectives induce different low-rank factorization geometries
even when they target the same positive-pair relation.}
\label{tab:geometry-map-rest}
\begin{tabularx}{\linewidth}{@{}
  >{\raggedright\arraybackslash}p{0.14\linewidth}
  >{\raggedright\arraybackslash}p{0.15\linewidth}
  >{\raggedright\arraybackslash}p{0.26\linewidth}
  >{\raggedright\arraybackslash}X@{}}
\toprule
\textbf{Objective} & \textbf{Target coordinate} & \textbf{Local weight} & \textbf{Factorization implication}\\
\midrule
LSIF / squared ratio fitting
  & \(K^\star\)
  & Constant under \(\mu\)
  & Ordinary \(L^2(\mu)\) factorization of the density-ratio kernel.\\
Global smooth \(f\)-divergence
  & \(K^\star\)
  & \(1/K^\star\)
  & Ratio errors are relative; low-affinity regions can receive larger local weight.\\
Exponentiated-score likelihood
  & \(S^\star=\log K^\star\)
  & \(K^\star\)
  & Score errors on positive-pair regions are emphasized.\\
Conditional KL / InfoNCE
  & \(S^\star\) modulo \(c(x)\)
  & Conditional Fisher metric
  & Requires gauge-aware factorization; after gauge fixing, weight is \(K^\star\).\\
Logistic / NCE
  & Posterior log-odds
  & \(\pi(1-\pi)K^\star/(\pi K^\star+1-\pi)\)
  & High ratios saturate through the classification link.\\
Brier classification
  & Posterior or logit
  & \(2\pi^2(1-\pi)^2(K^\star)^2/(\pi K^\star+1-\pi)^3\)
  & More bounded geometry, emphasizing intermediate posterior regions.\\
MMD / IPM
  & Pair distribution or moments
  & Dual critic norm
  & Not generally a pointwise curvature problem; requires dual-space analysis.\\
\bottomrule
\end{tabularx}
\end{table}

\noindent\textbf{KLIEP and global likelihood fitting.}
KLIEP-style objectives minimize \(\KL(p^+\|K\mu)\) over normalized ratios \(K\), or equivalently maximize \(\E_{p^+}[\log K]\) subject to \(\E_\mu[K]=1\). Locally, however, this is not ordinary squared ratio fitting: Theorem~\ref{thm:f-ratio-main} gives the weight \(1/K^\star\). If \(K=e^S\), Theorem~\ref{thm:f-score-main} instead gives the positive-pair score metric \(\E_{p^+}[(S-S^\star)^2]\).

\noindent\textbf{LSIF.}
Least-squares importance fitting corresponds to
\begin{equation}
    \frac12\E_\mu[(K-K^\star)^2]
    =
    \frac12\E_\mu[K^2]-\E_{p^+}[K]+\mathrm{const}.
\end{equation}
This is the clean setting in which ordinary spectral factorization of \(K^\star\) is loss-consistent.

\noindent\textbf{InfoNCE.} InfoNCE estimates \(S^\star=\log K^\star\) up to an anchor gauge, but its local metric is conditional Fisher:
\begin{equation}
    \E_{p(x)}
    \Var_{p^+(x'|x)}(h(x,x')).
\end{equation}
After gauge fixing, the metric becomes \(\E_{p^+}[h^2]\). This suggests that applying ordinary kernel PCA to an arbitrary InfoNCE score can be geometrically mismatched unless the gauge and weighting are handled.

\noindent\textbf{NCE and proper scoring rules.}
For balanced log-loss NCE, the Bayes logit is \(\log K^\star\), but the local score weight is $\frac{K^\star}{2(1+K^\star)}$, which saturates high ratios. Brier loss instead gives $\frac{(K^\star)^2}{(1+K^\star)^3}$.
Thus, changing the proper scoring rule changes the principal geometry along with the estimator.

\paragraph{Integral Probability Metrics (IPMs).}
Maximum Mean Discrepancy (MMD) and Wasserstein objectives define geometry through a dual critic class rather than pointwise curvature. They fit the modular framework, but their DPF analogue should be developed through moment or dual-space factorization rather than through Theorem~\ref{thm:second-order-rest} alone.

\section{Anisotropic-kernel Experiment: Effect of Parameterization}
\label{app:syn-broad-sharp-details}

Section~\ref{sec:anisotropic_experiment} shows that NWJ recovers the
localized factor $v$ with exponential parameterization, but the broad
factor $u$ with softplus parameterization. This may seem surprising,
since NWJ's ratio-coordinate curvature weights kernel errors by
$1/K^\star$, suggesting greater sensitivity to low-affinity regions.

The key distinction lies in where the rank constraint is imposed.
While the theoretical curvature describes errors in the kernel $K$,
our experiments constrain the rank of the score used to parameterize
$K$. To understand which components the model favors, we must
therefore express the local loss in the coordinates where this
constraint acts. We first examine the exponential parameterization
and then show how the resulting curvature changes under softplus.
\subsection{NWJ with Exponential Parameterization}
NWJ minimizes
\begin{equation}
    \mathcal{L}_{\mathrm{NWJ}}(\theta)
    =
    -\mathbb{E}_{p^+}[\log K_\theta]
    + \mathbb{E}_{\mu}[K_\theta],
\end{equation}
which requires $K_\theta>0$ and thus we use
\begin{equation}
\label{eq:syn-exp-param}
    K_\theta(x,x')
    =
    \exp\left(
        \frac{\langle\Phi(x),\Phi(x')\rangle}{\tau}
    \right).
\end{equation}
But by construction, the rank constraint acts on the inner-product score
\[
    S_\theta(x,x')
    =
    \log K_\theta(x,x')
    =
    \frac{\langle\Phi(x),\Phi(x')\rangle}{\tau}.
\]
and it need not act on $K_\theta$ as applying the exponential entrywise
does not preserve matrix rank. Thus, the rank-one model approximates
$S^\star=\log K^\star$ in score coordinates, rather than directly
approximating $K^\star$ by a rank-one kernel. We must therefore express
the local loss in terms of errors in $S$, not only errors in $K$.

To see how this parameterization changes the curvature, start with
the ratio-coordinate expansion from Theorem~\ref{thm:f-ratio-main}.
For a smooth $f$-divergence, with $P^\star=K^\star\mu$ and
$P_K=K\mu$, the local quadratic approximation is
\begin{equation}
\label{eq:syn-ratio-curvature}
    D_f(P^\star\|P_K)
    =\frac{f''(1)}{2}\,
     \E_\mu\!\left[\frac{(K-K^\star)^2}{K^\star}\right]
    +O\!\left(\E_\mu\!\left[
       \frac{|K-K^\star|^3}{(K^\star)^2}\right]\right).
\end{equation}
This implies that the errors in the affinity $K$ are weighted by $1/K^\star$.

We can now write $K=e^S$, $K^\star=e^{S^\star}$, and
$\varepsilon=S-S^\star$ and for a sufficiently small score error $\varepsilon$,
the exponential Taylor expansion gives
\begin{equation}
\label{eq:syn-exp-residual}
    K-K^\star
    =K^\star(e^\varepsilon-1)
    =K^\star\varepsilon+O(K^\star|\varepsilon|^2).
\end{equation}
Squaring this expression introduces the factor $(K^\star)^2$:
\begin{equation}
\label{eq:syn-exp-squared-residual}
    (K-K^\star)^2
    =(K^\star)^2\varepsilon^2
    +O((K^\star)^2|\varepsilon|^3).
\end{equation}
Substituting into \eqref{eq:syn-ratio-curvature}, including its
cubic remainder, yields
\begin{equation}
\label{eq:syn-exp-curvature-change}
    D_f(P^\star\|P_K)
    =\frac{f''(1)}{2}\,
      \E_\mu[K^\star\varepsilon^2]
     +O\!\left(\E_\mu[K^\star|\varepsilon|^3]\right).
\end{equation}
The score-coordinate curvature weight is therefore
$\widetilde w_d(a)=a f''(1)$.\\

For NWJ, the corresponding KL generator is
$f(t)=t\log t-t+1$, so $f''(1)=1$ and the weight is
$K^\star$, consistent with Theorem~\ref{thm:f-score-main}.
This emphasizes the localized high-affinity component $v$ and hence NWJ-exp recovers $v$ with cosine similarity $0.996$
(Table~\ref{tab:anisotropic_recovery}).

\subsection{NWJ with Softplus Parameterization}
We keep the NWJ loss and training protocol fixed, changing only
the parameterization to
\begin{equation}
\label{eq:syn-softplus-param}
    K_\theta(x,x')
    =
    \operatorname{softplus}\left(
        \frac{\langle\Phi(x),\Phi(x')\rangle}{\tau}
    \right),
\end{equation}
where $\operatorname{softplus}(z)=\log(1+e^z)$.
Both parameterizations ensure positive affinities, but softplus
grows approximately linearly
for large positive scores instead of exponentially.

More generally, for a positive, differentiable, invertible parameterization
$K_\theta=g(S_\theta)$, the chain rule converts the
ratio-coordinate weight $1/K^\star$ into the score-coordinate weight as follows:
\begin{equation}
\label{eq:syn-general-link-weight}
    \widetilde{w}_g(K^\star)
    \propto
    \frac{[g'(S_g^\star)]^2}{K^\star},
    \qquad
    S_g^\star=g^{-1}(K^\star).
\end{equation}
For exponential parameterization we had, $S_{\exp}^\star=\log K^\star$
and $g'(S_{\exp}^\star)=K^\star$, giving
$\widetilde{w}_{\exp}(K^\star)\propto K^\star$.
For softplus parameterization, the optimal score is instead
$S_{\mathrm{sp}}^\star=\log(e^{K^\star}-1)$. Hence,
\[
    g'(S_{\mathrm{sp}}^\star)
    =
    \operatorname{sigmoid}(S_{\mathrm{sp}}^\star)
    =
    1-e^{-K^\star},
\]
giving
\begin{equation}
\label{eq:syn-softplus-weight}
    \widetilde{w}_{\mathrm{softplus}}(K^\star)
    \propto
    \frac{(1-e^{-K^\star})^2}{K^\star}.
\end{equation}
At large $K^\star$, the numerator approaches $1$, so this
weight behaves like $1/K^\star$ rather than $K^\star$.
The approximation is not exact over the whole affinity range,
and softplus, like the exponential, does not preserve matrix rank.
Despite this, the change in effective weighting is enough to change the
result: NWJ-softplus recovers $u$ with cosine similarity $0.954$,
close to uLSIF's $0.958$ (Table~\ref{tab:anisotropic_recovery}).

To conclude, 
NWJ-exp and NWJ-softplus use the same loss but recover different
components: $v$ and $u$, respectively. In contrast, uLSIF and
NWJ-softplus use different losses but both recover $u$. This highlights the importance of parameterization. Although the
NWJ loss itself remains unchanged, the rank-one constraint acts on
the score rather than the kernel. Different parameterizations
therefore induce different score-coordinate curvature weights and
different families of representable kernels. Consequently, the
learned component depends on both the discrepancy and the
parameterization.

\section{Legendre-Kernel Experiment: Additional Details}
\label{app:legendre-details}

We provide the kernel construction, eigenfunction extraction
procedure, and additional results for the experiment in
Section~\ref{sec:mercer_experiment}.

\paragraph{Kernel construction.}
Let $P_n$ be the degree-$n$ Legendre polynomial on $[-1,1]$.
For $p=\mathrm{Unif}[-1,1]$ and $\mu=p\otimes p$,
the normalized Legendre basis is
\begin{equation}
    \varphi_n(x)=\sqrt{2n+1}\,P_n(x),
    \qquad
    P_n(x)=\frac{1}{2^n n!}\frac{d^n}{dx^n}(x^2-1)^n.
\end{equation}
These functions are orthonormal in $L^2(p)$, with
$\varphi_0=1$. The kernel in \eqref{eq:mercer_kernel}
uses $\lambda_0=1$ and
\[
    \lambda_i=\frac{e^{-0.5i}}
    {\sum_{j=1}^{7}(2j+1)e^{-0.5j}},
    \qquad i=1,\ldots,7.
\]
Since $|\varphi_i(x)|\leq\sqrt{2i+1}$ and
$\sum_{i=1}^{7}(2i+1)\lambda_i=1$, we have
$K^\star(x,x')\geq0$. Moreover, orthogonality gives
$\E_{x'\sim p}[K^\star(x,x')]=1$ for every $x$ and
$\E_{\mu}[K^\star]=1$. Thus $p^+=K^\star\mu$ is a
valid joint distribution with uniform marginals.
Positive pairs are generated by rejection sampling
from $p^+$.

\paragraph{Training and eigenfunction extraction.}
We train an MLP with four GELU hidden layers of width $128$
and a five-dimensional output. All objectives use
$10^5$ Adam steps, batch size $2000$, learning rate
$10^{-3}$, temperature $\tau=1$, and seed $42$.
SCL parameterizes the affinity directly as
$K_\theta=\langle\Phi,\Phi'\rangle$, while the other
objectives use $K_\theta=\exp(\langle\Phi,\Phi'\rangle)$.
Thus the rank-five constraint applies to the kernel
for SCL and to the score for the other objectives.

The learned features span a subspace but need not be
individual eigenfunctions. To identify individual
directions, we use feature-space moment eigendecompositions
inspired by Rayleigh--Ritz post-processing
\citep{Ritz+1909+1+61,PhysRev.43.830,trefethen1997numerical,ryu2024operator,varici2025eigenfunction}.

For SCL, we follow Algorithm~4 of
\citet{varici2025eigenfunction} by diagonalizing the
uncentered feature second-moment matrix
\begin{equation*}
    G=\E_{x\sim p}[\Phi(x)\Phi(x)^\top]
\end{equation*}
and whitening its eigendirections by the inverse square
roots of their eigenvalues.

For the other objectives, we diagonalize the symmetrized
positive-pair cross-moment
\begin{equation*}
    C=\frac12\E_{(x,x')\sim p^+}\!\left[
        \Phi(x)\Phi(x')^\top+
        \Phi(x')\Phi(x)^\top
    \right].
\end{equation*}
Equivalently, $C$ is the symmetrized form of
$\E_\mu[K^\star\Phi(x)\Phi(x')^\top]$: it uses the
true positive-pair distribution, not the learned
$K_\theta$. This is analogous to Algorithm~2 of
\citet{varici2025eigenfunction}, although our non-SCL
encoders are not constrained to produce orthonormal
features; unlike SCL, these directions are not whitened.

Both moments are estimated using $100$ batches of
$2000$ samples. We evaluate the five rotated functions
on a $500$-point uniform grid, normalize them to unit
root-mean-square value, and use sign-invariant Hungarian
matching against $\varphi_1,\ldots,\varphi_4$.
One direction remains unmatched; for SCL, it
corresponds to the constant mode.

\paragraph{Why SCL recovers the leading modes.}
At the population level, spectral contrastive loss (SCL)
minimizes $\E_\mu[(K_\theta-K^\star)^2]$ up to an
additive constant, so its curvature weight is
$w_d\equiv1$. Proposition~\ref{prop:eckart-young-rest}
then shows that the optimal rank-five approximation
retains $\varphi_0,\ldots,\varphi_4$.

\paragraph{Why other objectives give similar results.}
For pointwise discrepancies, Theorem~\ref{thm:second-order-rest}
gives a local weighted squared-error approximation in
the fitted coordinate. InfoNCE instead has the conditional
curvature described by Theorem~\ref{thm:conditional-fisher-rest},
which reduces to positive-pair score weighting after
fixing the anchor-dependent gauge. Two observations help
explain the similar recovery across objectives.

First, $K^\star$ is close to $1$ on most independent
pairs: the mean of $|K^\star-1|$ is $0.070$ and its
$95$th percentile is $0.147$. As a result,
$\log K^\star\approx K^\star-1$ for most pairs, with
relative $L^2(\mu)$ error
\begin{equation}
    \frac{\|\log K^\star-(K^\star-1)\|_{L^2(\mu)}}
         {\|K^\star-1\|_{L^2(\mu)}}\approx0.11.
\end{equation}
Thus, the ratio and exponential-score parameterizations
fit similar nonconstant structure, even though their
rank constraints act on different coordinates.

Second, the representative pointwise curvature weights
vary little across most independent pairs.
Table~\ref{tab:syn-legendre-weights} reports their means
and coefficients of variation (CVs) over $10{,}000$
independent pairs from $\mu$, along with the full-domain
maximum-to-minimum ratios.

\begin{table}[H]
\centering
\small
\begin{tabular}{l c c c c}
\toprule
Loss family & \(w_d(K^\star)\) & Mean & CV & \(\max/\min\) \\
\midrule
SCL                       & \(1\)                          & \(1.00\) & \(0.00\) & \(1.00\) \\
Ratio \(f\)-divergence    & \(1/K^\star\)                  & \(1.01\) & \(0.08\) & \(2.28\) \\
Score \(f\)-divergence    & \(K^\star\)                    & \(1.00\) & \(0.09\) & \(2.28\) \\
NT-Logistic               & \(K^\star/[2(1+K^\star)]\)     & \(0.25\) & \(0.04\) & \(1.43\) \\
Brier                     & \((K^\star)^2/(1+K^\star)^3\)  & \(0.13\) & \(0.04\) & \(1.27\) \\
\bottomrule
\end{tabular}
\caption{Representative curvature weights from
Theorems~\ref{thm:f-ratio-main},~\ref{thm:f-score-main},
and~\ref{thm:proper-loss-rest}. Means and CVs are computed
from $10{,}000$ independent pairs drawn from $\mu$;
$\max/\min$ is evaluated over the whole kernel domain,
not just the sampled pairs.}
\label{tab:syn-legendre-weights}
\end{table}

All reported CVs are at most $0.09$, indicating
limited weight variation across typical input pairs.
However, the full-domain ratios show that these weights
are not uniformly constant. The local weighted
approximation problems therefore resemble their
constant-weight counterparts over most pairs, which
helps explain the similar empirical recovery without
implying exact equivalence.

\begin{figure}[!htbp]
\centering

\begin{subfigure}{0.9\textwidth}
    \centering
    \includegraphics[width=\linewidth]{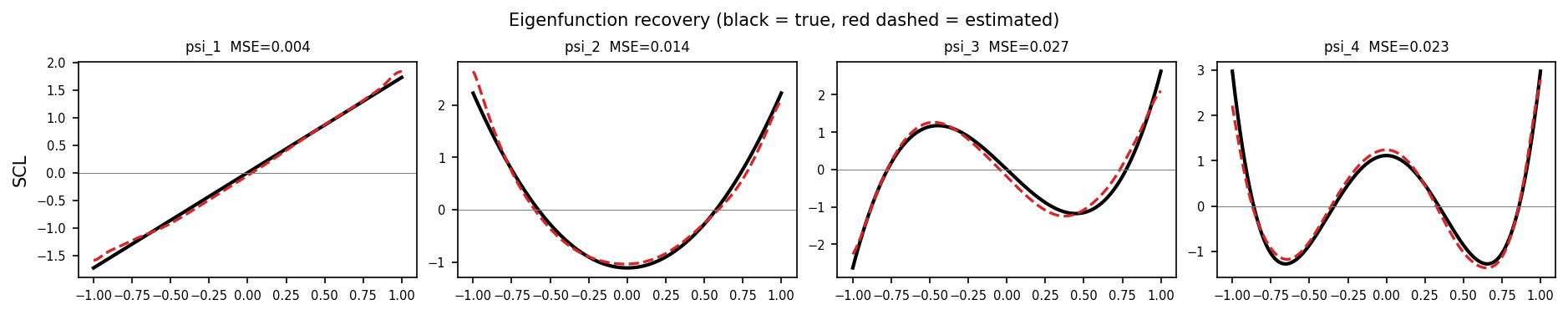}
    \caption{SCL}
\end{subfigure}

\begin{subfigure}{0.9\textwidth}
    \centering
    \includegraphics[width=\linewidth]{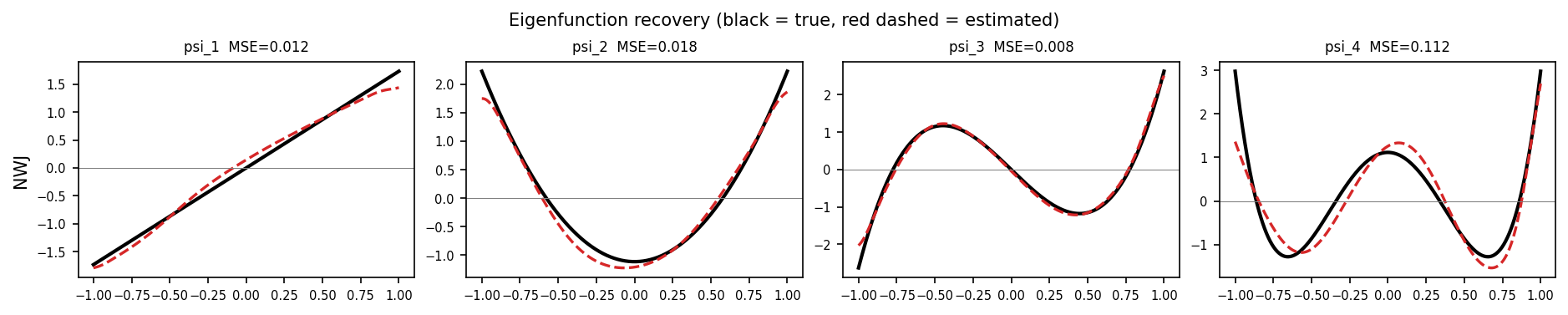}
    \caption{NWJ}
\end{subfigure}

\begin{subfigure}{0.9\textwidth}
    \centering
    \includegraphics[width=\linewidth]{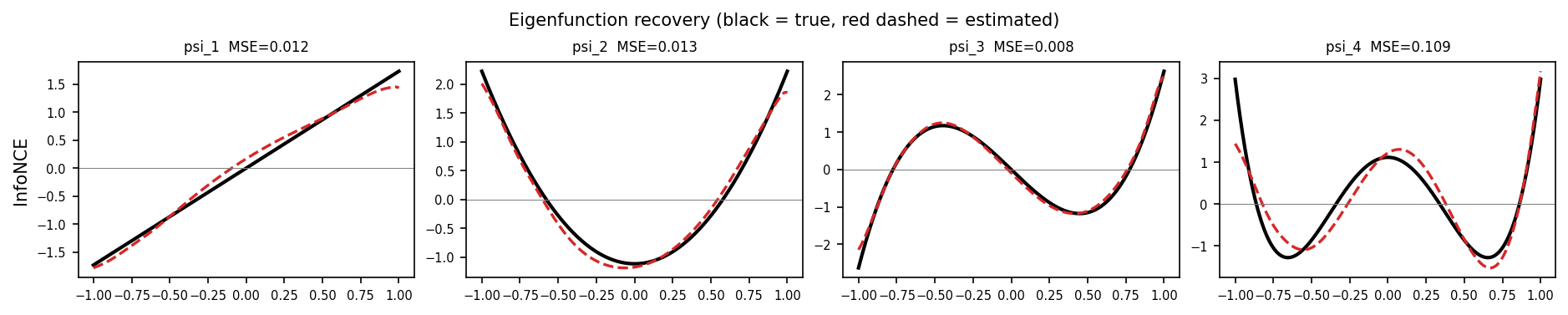}
    \caption{InfoNCE}
\end{subfigure}

\begin{subfigure}{0.9\textwidth}
    \centering
    \includegraphics[width=\linewidth]{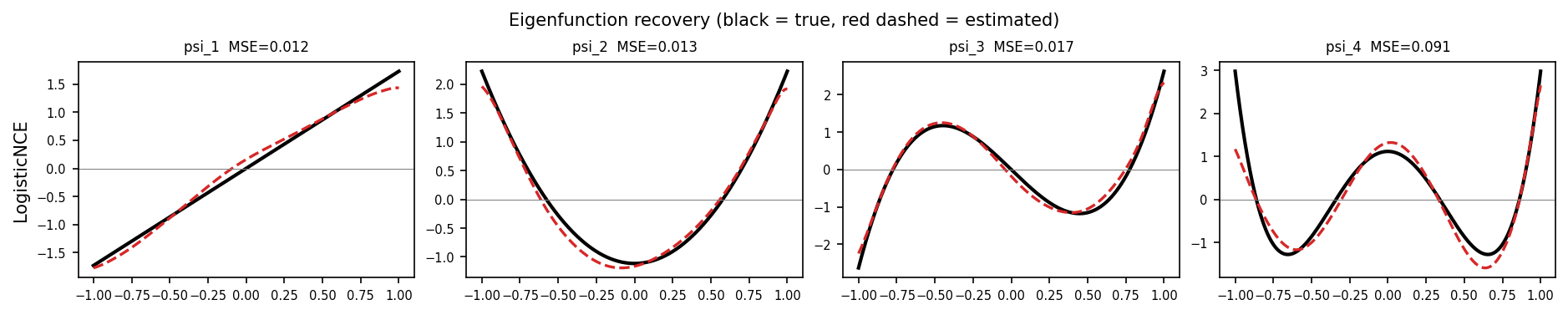}
    \caption{NT-Logistic}
\end{subfigure}

\begin{subfigure}{0.9\textwidth}
    \centering
    \includegraphics[width=\linewidth]{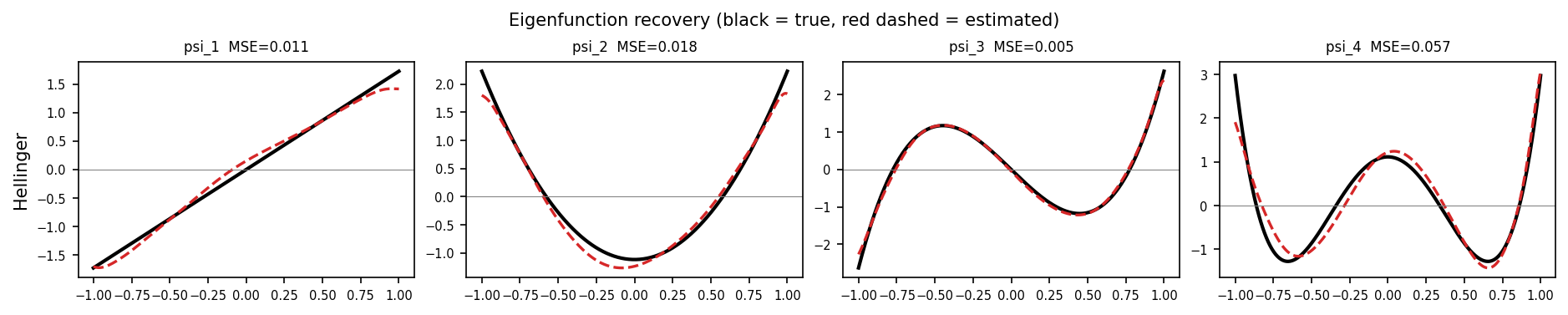}
    \caption{Hellinger}
\end{subfigure}

\begin{subfigure}{0.9\textwidth}
    \centering
    \includegraphics[width=\linewidth]{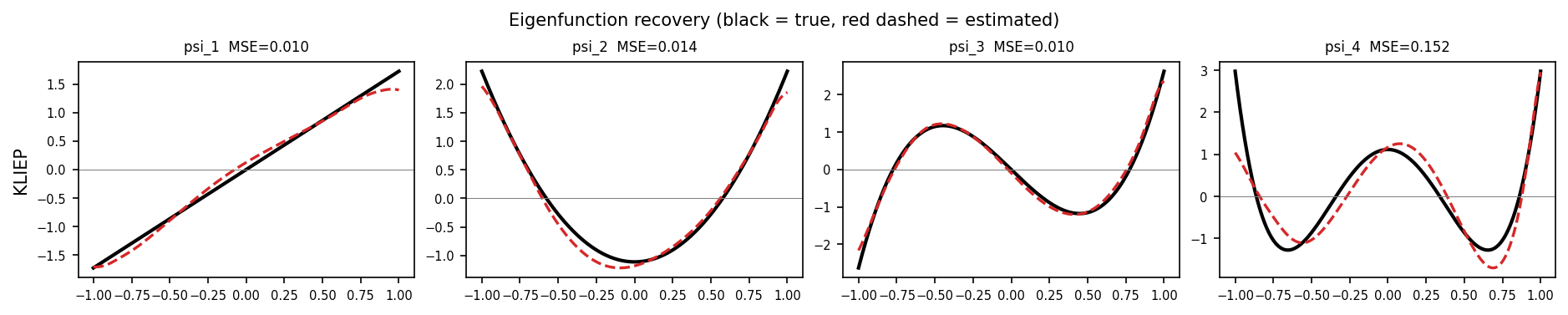}
    \caption{KLIEP}
\end{subfigure}

\caption{Legendre eigenfunction recovery for the kernel in
\eqref{eq:mercer_kernel}. Each panel compares four recovered
functions (red, dashed) with the reference functions
$\varphi_1,\ldots,\varphi_4$ (black). The encoder has five
dimensions, one of which is left unmatched. Results across
the six objectives are broadly similar up to matching,
sign, and applicable gauge freedom, although recovery
errors vary across objectives and eigenfunctions.}
\label{fig:legendre-recovery}
\end{figure}

Together with the nonconstant eigenvalue separation
$\lambda_i/\lambda_{i+1}=e^{0.5}\approx1.65$ for
$i\geq1$, these observations are consistent with the
similar functions recovered in
Figure~\ref{fig:legendre-recovery}.
The curvature argument remains local: it does not
guarantee identical global solutions or bound the
rotation of the recovered subspaces.

\section{Experiments on real tabular data}
\label{app:real-data}

In these supplementary experiments, we compare DPF
representations across discrepancy, parameterization, and
normalization choices using downstream predictive performance
on real-world tabular datasets. These results complement,
rather than directly measure, the principal-function recovery
studied in Section~\ref{sec:experiments}.

We performed our experiments on 14 standard tabular benchmarks
drawn from the UCI Machine Learning Repository (Adult,
Arrhythmia, CNAE-9, Shuttle, Forest Cover Type, Wave Energy,
Naval Propulsion), the OpenML AutoML Benchmark / AutoML
Challenge suite (Volkert, Helena, Jannis, Fabert, Dilbert,
Dionis), and Kaggle (Miami Housing).

The datasets vary substantially in sample size and
dimensionality, with Forest containing 581,012 observations
and Dilbert having 2,000 features. They include 11
classification and three regression tasks (Wave Energy,
Naval Propulsion, and Miami Housing).

Feature types are deliberately heterogeneous: some datasets
are purely numerical (\eg Naval Propulsion, Shuttle), some
are high-dimensional, sparse, or categorical (CNAE-9,
Dilbert), and several mix continuous and categorical
attributes (Adult, Jannis, Miami Housing). A subset contains
missing values, most notably Adult and Arrhythmia, while
the remainder are fully observed. Class distributions also
vary widely, ranging from approximately uniform to heavily
skewed, with Shuttle, Forest, and Arrhythmia in particular
exhibiting strongly imbalanced majority classes.

This diversity in scale, dimensionality, feature composition,
completeness, and label balance allows us to assess model
behavior across a broad cross-section of tabular regimes.

\subsection{SCARF-augmentation experiments}
\label{app:SCARF}

As in recent works on tabular data
\citep{zhu2023xtab,pmlr-v288-kim25a,somepalli2021saint},
we use a transformer-based encoder that processes input
features as discrete column groups. Categorical columns
are one-hot encoded into groups corresponding to their
original features, while numerical columns remain scalar
inputs. We apply SCARF~\citep{bahri2022scarf} corruption
to produce an augmented row $c$ from a clean row $x$.

Numerical columns are projected using
\(\mathbf{e}_x=\operatorname{ReLU}(\mathbf{a}x+\mathbf{b})\),
with learnable parameters for each column, and categorical
groups use learnable projections. Positional embeddings
are shared within each original column group.

We use gradient clipping and a log-sum-exp implementation
of InfoNCE for numerical stability.
LayerNorm~\citep{ba2016layer} is retained at the encoder
output during both training and inference; removing it
at inference produced inconsistent probing results.

Training uses separate encoders for $x$ and its augmentation
$c$. Downstream evaluation freezes the clean-data encoder
and trains the probes described below on its representations.
These experiments were run on 10 NVIDIA L40S GPUs.

\noindent\textbf{Protocol.}
We compare representations on $14$ tabular benchmarks
(11 classification and 3 regression tasks). For each
dataset, six self-supervised objectives, SCL, uLSIF,
KLIEP, NWJ, InfoNCE, and NT-Logistic, are used to
pretrain two encoders $\Phi_{\theta_1}$ and
$\Psi_{\theta_2}$ using the 70\% training split and
its SCARF augmentations.

We evaluate exponential dot-product ($p_1$), RBF ($p_2$),
and, where applicable, linear ($p_3$) kernel
parameterizations. After pretraining, the clean-data
encoder is frozen and evaluated using logistic/linear
regression, $k$-nearest neighbors, and a single-hidden-layer
MLP.

Each cell of Table~\ref{tab:downstream-eval} reports the
best score across these three probes for the corresponding
dataset, loss, and parameterization. Classification datasets
report accuracy, while regression datasets report $R^2$.
Probe evaluation uses five-fold cross-validation on the
held-out 30\% split, except for Dionis, where memory
constraints required a single train--test split.
Bold entries indicate the strongest SSL configurations
within each dataset row.

Table~\ref{tab:downstream-eval} reports the results,
discussed in detail next.

\noindent\textbf{Comparison of SSL Objectives.}
InfoNCE is the most consistent self-supervised objective
in our suite, attaining or tying for the best SSL score
on $11$ of $14$ datasets, including the perfect-score
tie on Wave Energy.

NWJ is also competitive, attaining the best SSL score
on Naval Propulsion ($0.388$) and tying for the best
score on Shuttle ($0.997$). SCL achieves the strongest
performance on Miami Housing ($0.780$) and CNAE-9
($0.565$). uLSIF is competitive on Forest and CNAE-9
and also ties for the best score on Shuttle.

KLIEP and NT-Logistic are generally weaker, although
their performance varies across datasets. KLIEP performs
particularly poorly on Dionis, achieving only $0.017$
accuracy under both $p_1$ and $p_2$. This suggests
potential instability on this high-cardinality task,
although the results alone do not establish its cause.

\noindent\textbf{Kernel parameterization.}
The exponential-dot-product kernel ($p_1$) and the RBF
kernel ($p_2$) alternate as the best choice without
a clear winner: neither dominates the other across our
benchmarks. The linear kernel ($p_3$, available for SCL
and uLSIF only) is generally the weakest, with exceptions
on Arrhythmia, where the small holdout size makes
comparisons noisy, and on Wave Energy, where all
configurations achieve $R^2\approx1$.

\noindent\textbf{Probe choice and linear separability.}
The linear probe achieves the best SSL score on $9$ of
$14$ datasets, indicating that the representations learned
by our encoders are approximately linearly separable
for most downstream tasks. The MLP probe wins on the
three largest datasets (Forest, Dionis, Shuttle), where
additional probe capacity is rewarded by the larger
evaluation pool. KNN is rarely the best choice, and is
the strongest probe only on Naval Propulsion, a dataset
on which all SSL encoders perform poorly to begin with.

\begin{table}
\centering
\caption{Downstream evaluation of self-supervised
representations across $14$ tabular benchmarks.
Each cell reports the best score across linear,
$k$-NN, and MLP probes. Classification datasets
report accuracy; regression datasets (Miami Housing,
Naval Prop., Wave Energy) report $R^2$.
\textbf{Bold} denotes the best SSL configuration
within each row, including ties.}
\label{tab:downstream-eval}
\small
\setlength{\tabcolsep}{3pt}
\resizebox{\textwidth}{!}{%
\begin{tabular}{l ccc ccc cc cc cc cc}
\toprule
 & \multicolumn{3}{c}{SCL} & \multicolumn{3}{c}{uLSIF} & \multicolumn{2}{c}{KLIEP} & \multicolumn{2}{c}{NWJ} & \multicolumn{2}{c}{InfoNCE} & \multicolumn{2}{c}{NT-Log} \\
\cmidrule(lr){2-4} \cmidrule(lr){5-7} \cmidrule(lr){8-9} \cmidrule(lr){10-11} \cmidrule(lr){12-13} \cmidrule(lr){14-15}
Dataset & $p_1$ & $p_2$ & $p_3$ & $p_1$ & $p_2$ & $p_3$ & $p_1$ & $p_2$ & $p_1$ & $p_2$ & $p_1$ & $p_2$ & $p_1$ & $p_2$ \\
\midrule
Adult            & 0.789 & 0.789 & 0.786 & 0.788 & 0.796 & 0.752 & 0.749 & 0.749 & 0.787 & 0.782 & 0.795 & \textbf{0.798} & 0.783 & 0.788 \\
Volkert          & 0.585 & 0.515 & 0.497 & 0.577 & 0.500 & 0.535 & 0.574 & 0.557 & 0.583 & 0.500 & 0.596 & \textbf{0.606} & 0.551 & 0.514 \\
Helena           & 0.255 & 0.227 & 0.218 & 0.223 & 0.226 & 0.246 & 0.140 & 0.109 & 0.275 & 0.222 & \textbf{0.297} & 0.296 & 0.216 & 0.211 \\
Jannis           & 0.591 & 0.583 & 0.615 & 0.623 & 0.622 & 0.629 & 0.474 & 0.496 & 0.648 & 0.620 & \textbf{0.656} & 0.647 & 0.620 & 0.621 \\
Forest           & 0.767 & 0.678 & 0.684 & 0.828 & 0.644 & 0.846 & 0.698 & 0.677 & 0.878 & 0.685 & 0.877 & \textbf{0.879} & 0.869 & 0.708 \\
Fabert           & 0.290 & 0.322 & 0.321 & 0.293 & 0.304 & 0.297 & 0.330 & 0.350 & 0.295 & 0.296 & \textbf{0.375} & 0.373 & 0.341 & 0.315 \\
Dilbert          & 0.520 & 0.631 & 0.498 & 0.542 & 0.522 & 0.564 & 0.671 & 0.688 & 0.540 & 0.525 & 0.629 & \textbf{0.761} & 0.649 & 0.600 \\
Dionis           & 0.617 & 0.227 & 0.207 & 0.563 & 0.112 & 0.577 & 0.017 & 0.017 & 0.744 & 0.127 & 0.774 & \textbf{0.806} & 0.318 & 0.160 \\
Arrhythmia       & 0.500 & 0.625 & 0.750 & 0.625 & 0.500 & 0.750 & 0.625 & 0.500 & 0.500 & 0.625 & \textbf{0.875} & \textbf{0.875} & 0.625 & 0.625 \\
Miami Housing    & 0.729 & \textbf{0.780} & 0.634 & 0.648 & 0.657 & 0.660 & 0.556 & 0.538 & 0.652 & 0.687 & 0.698 & 0.680 & 0.545 & 0.665 \\
Naval Prop.      & 0.337 & 0.102 & $-$0.000 & 0.358 & 0.013 & 0.304 & $-$0.000 & $-$0.000 & \textbf{0.388} & 0.054 & 0.341 & 0.337 & $-$0.000 & 0.147 \\
Wave Energy      & \textbf{1.000} & \textbf{1.000} & \textbf{1.000} & \textbf{1.000} & \textbf{1.000} & \textbf{1.000} & \textbf{1.000} & \textbf{1.000} & \textbf{1.000} & \textbf{1.000} & \textbf{1.000} & \textbf{1.000} & \textbf{1.000} & \textbf{1.000} \\
Shuttle          & 0.992 & 0.994 & 0.995 & 0.994 & 0.994 & \textbf{0.997} & 0.881 & 0.875 & \textbf{0.997} & 0.995 & \textbf{0.997} & \textbf{0.997} & 0.940 & 0.993 \\
CNAE-9           & 0.447 & \textbf{0.565} & 0.373 & 0.256 & 0.478 & 0.346 & 0.373 & 0.491 & 0.231 & 0.336 & 0.281 & 0.410 & 0.287 & 0.441 \\
\bottomrule
\end{tabular}}
\end{table}

\subsection{Dual-encoder tabular experiments with label-as-augmentation}
\label{sec:dual-tabular}

The SCARF experiment in Section~\ref{app:SCARF} uses
feature augmentation as its positive-pair mechanism.
Here we study a complementary, label-supervised
asymmetric construction: the first input $x$ is the
feature vector and the second $y$ is its label, giving
the positive-pair density ratio
\begin{equation}
\label{eq:dual-pmi}
    K^\star(x,y) \;=\; \frac{p(x,y)}{p(x)\,p(y)}
\end{equation}
whose logarithm is the classical pointwise mutual
information between features and labels.

We compare the downstream performance of low-dimensional
representations learned under different objectives and
admissible parameterizations; agreement in probe scores
need not imply identical learned representations.

\noindent\textbf{Architecture.}
We train two encoders simultaneously:
$\Phi_x:\mathcal X\to\R^{d}$ (feature side) and
$\Psi_y:\mathcal Y\to\R^{d}$ (label side), both MLPs
with hidden widths $[256,128]$ and embedding dimension
$d=128$.

The positive-pair distribution is the empirical joint
$(x,y)\sim p(x,y)$ (sampled via the labelled training set);
the product-of-marginals distribution $\mu$ is sampled by
independently shuffling $x$ and $y$.

For regression datasets $y$ is the scalar target; for
classification $y$ is the one-hot label. Each encoder
respects the heterogeneous tabular feature types:
numerical columns are projected via learnable affine maps,
categorical groups via embedding tables.

After pretraining, the label-side encoder $\Psi_y$ is
discarded; downstream evaluation uses only the
feature-side $\Phi_x$.

\noindent\textbf{Protocol.}
For each (dataset, loss, parameterization, $\tau$) cell
we pretrain for $100$ epochs with Adam (learning rate
$10^{-3}$, batch size $512$, weight decay $10^{-4}$),
$\tau\in\{0.1,0.5,1.0\}$, and select the validation-best
$\tau$ per cell.

Test-set evaluation uses ridge regression on the frozen
$\Phi_x$ embeddings: numerical labels for regression,
one-hot regression for classification. We report $R^2$
(rather than accuracy) so the same metric applies
across both task types.

We use the same parameterization notation as in
Appendix~\ref{app:SCARF}: $p_1$ is exponential dot
product, $p_2$ is RBF, and $p_3$ is dot product.
We omit $p_3$ for Hellinger and KLIEP because their
positive-ratio formulations require $K_\theta>0$,
which an unrestricted dot-product affinity does not
guarantee.

Results are averaged over $3$ seeds. The full grid
covers the same $14$ tabular benchmarks as
Appendix~\ref{app:SCARF}.

\noindent\textbf{Results.}
Table~\ref{tab:dual-tabular} reports the full $R^2$ grid.
Parameterization has a substantial effect in several
dataset--objective combinations: InfoNCE with $p_3$,
for example, underperforms its other parameterizations
on Forest and Wave Energy.

This is an observed parameterization sensitivity, not a
positivity violation implied by the softmax itself,
which accepts real-valued logits.

We focus on the ten datasets where all five objectives
achieve best-parameterization $R^2>0.1$.
Table~\ref{tab:dual-best-per-loss} reports the best
parameterization per (dataset, loss) cell for this subset.

Once each loss is given an admissible parameterization,
the five losses agree to within $\Delta R^2\leq0.05$
on $8$ of $10$ datasets. Miami Housing has the
largest between-objective spread ($\Delta R^2=0.091$),
with uLSIF strongest.

This difference is compatible with distinct effective
geometries, but does not directly establish the
factor-level disagreement described by
Corollary~\ref{cor:coordinate-mismatch-main}.

\begin{table}[h]
\centering
\caption{Dual-encoder ridge $R^2$ (test, mean over
$3$ seeds) on $14$ tabular benchmarks under the
label-as-augmentation positive-pair kernel
\eqref{eq:dual-pmi}. $p_1$ exp dot, $p_2$ RBF,
$p_3$ dot. \textbf{Bold} marks the best
parameterization in each (dataset, loss) cell;
\underline{underlined} marks the best loss
within each dataset.}
\label{tab:dual-tabular}
\small
\setlength{\tabcolsep}{3pt}
\resizebox{\textwidth}{!}{%
\begin{tabular}{l ccc ccc ccc cc cc}
\toprule
& \multicolumn{3}{c}{uLSIF} & \multicolumn{3}{c}{InfoNCE} & \multicolumn{3}{c}{NT-Logistic} & \multicolumn{2}{c}{Hellinger} & \multicolumn{2}{c}{KLIEP} \\
\cmidrule(lr){2-4}\cmidrule(lr){5-7}\cmidrule(lr){8-10}\cmidrule(lr){11-12}\cmidrule(lr){13-14}
Dataset & \(p_1\) & \(p_2\) & \(p_3\) & \(p_1\) & \(p_2\) & \(p_3\) & \(p_1\) & \(p_2\) & \(p_3\) & \(p_1\) & \(p_2\) & \(p_1\) & \(p_2\) \\
\midrule
Adult & 0.395 & \textbf{0.420} & 0.415 & 0.414 & \textbf{0.415} & 0.345 & 0.423 & 0.426 & \underline{\textbf{0.427}} & 0.411 & \textbf{0.417} & 0.422 & \textbf{0.425} \\
Volkert & 0.991 & \textbf{0.993} & 0.992 & 0.975 & \textbf{0.979} & 0.944 & \underline{\textbf{0.997}} & 0.989 & 0.984 & \textbf{0.988} & 0.985 & \textbf{0.988} & 0.982 \\
Helena & \textbf{0.993} & 0.982 & 0.983 & \textbf{0.985} & 0.981 & 0.947 & \underline{\textbf{0.994}} & 0.981 & 0.972 & \textbf{0.983} & 0.982 & 0.982 & \textbf{0.985} \\
Jannis & \textbf{0.989} & 0.984 & 0.987 & \textbf{0.979} & 0.977 & 0.869 & \underline{\textbf{0.995}} & 0.984 & 0.978 & \textbf{0.982} & \textbf{0.982} & \textbf{0.984} & 0.983 \\
Forest & 0.981 & 0.976 & \underline{\textbf{0.983}} & \textbf{0.980} & 0.979 & 0.615 & \textbf{0.982} & 0.977 & 0.970 & 0.974 & \textbf{0.977} & \textbf{0.980} & 0.979 \\
Fabert & \(-0.142\) & \(-0.057\) & \underline{\textbf{0.149}} & \textbf{0.006} & \(-0.030\) & 0.004 & \(-0.055\) & \(-0.150\) & \textbf{0.045} & \(-0.094\) & \textbf{\(-0.087\)} & \textbf{\(-0.008\)} & \(-0.010\) \\
Dilbert & \underline{\textbf{0.980}} & 0.965 & 0.937 & 0.891 & \textbf{0.929} & 0.789 & 0.923 & \textbf{0.946} & 0.875 & 0.949 & \textbf{0.953} & 0.917 & \textbf{0.927} \\
Dionis & \(-0.052\) & \textbf{\(-0.001\)} & \(-0.003\) & \textbf{\(-0.010\)} & \(-0.021\) & \(-0.019\) & \textbf{0.003} & \(-0.002\) & \(-0.001\) & \(-0.001\) & \underline{\textbf{0.004}} & \textbf{0.001} & \(-0.005\) \\
Arrhythmia & \(-0.178\) & \textbf{\(-0.072\)} & \(-0.333\) & \(-0.617\) & \(-0.305\) & \textbf{\(-0.125\)} & \(-0.402\) & \(-0.097\) & \underline{\textbf{0.219}} & \(-0.266\) & \textbf{\(-0.041\)} & \(-0.548\) & \textbf{\(-0.076\)} \\
Miami Housing & \underline{\textbf{0.885}} & 0.819 & 0.807 & 0.770 & \textbf{0.804} & 0.777 & 0.789 & \textbf{0.825} & 0.781 & \textbf{0.859} & 0.806 & 0.750 & \textbf{0.794} \\
Naval Prop. & 0.988 & \textbf{0.989} & 0.986 & 0.956 & 0.963 & \underline{\textbf{0.996}} & \textbf{0.981} & 0.980 & 0.960 & \textbf{0.984} & 0.980 & 0.951 & \textbf{0.966} \\
Wave Energy & 0.784 & \textbf{0.787} & 0.771 & 0.736 & \textbf{0.775} & 0.420 & 0.774 & \textbf{0.790} & 0.742 & 0.745 & \textbf{0.784} & 0.748 & \underline{\textbf{0.792}} \\
Shuttle & \underline{\textbf{0.079}} & 0.006 & 0.006 & 0.006 & 0.007 & \textbf{0.023} & 0.005 & 0.006 & \textbf{0.008} & \(-0.002\) & \textbf{0.005} & \textbf{0.007} & \textbf{0.007} \\
CNAE-9 & \textbf{0.225} & 0.164 & 0.180 & 0.248 & \textbf{0.266} & 0.238 & \underline{\textbf{0.268}} & 0.232 & 0.254 & \textbf{0.259} & 0.181 & \textbf{0.262} & 0.253 \\
\bottomrule
\end{tabular}}
\end{table}

\begin{table}[h]
\centering
\caption{Best parameterization per (dataset, loss)
cell, restricted to the ten datasets where every
loss attains a best-parameterization $R^2>0.1$.
Spread is the maximum minus minimum across the
five losses; rows are ordered by spread.
The five losses agree to within $\Delta R^2\leq0.05$
on $8$ of $10$ datasets. Comparable downstream
performance does not by itself imply identical
learned representations.}
\label{tab:dual-best-per-loss}
\small
\begin{tabular}{l c c c c c c}
\toprule
Dataset & uLSIF & InfoNCE & NT-Log & Hellinger & KLIEP & spread \\
\midrule
Forest        & 0.983 & 0.980 & 0.982 & 0.977 & 0.980 & \(\mathbf{0.006}\) \\
Helena        & 0.993 & 0.985 & 0.994 & 0.983 & 0.985 & \(\mathbf{0.011}\) \\
Adult         & 0.420 & 0.415 & 0.427 & 0.417 & 0.425 & \(\mathbf{0.012}\) \\
Jannis        & 0.989 & 0.979 & 0.995 & 0.982 & 0.984 & \(\mathbf{0.016}\) \\
Wave Energy   & 0.787 & 0.775 & 0.790 & 0.784 & 0.792 & \(\mathbf{0.017}\) \\
Volkert       & 0.993 & 0.979 & 0.997 & 0.988 & 0.988 & \(\mathbf{0.018}\) \\
Naval Prop.   & 0.989 & 0.996 & 0.981 & 0.984 & 0.966 & \(\mathbf{0.030}\) \\
CNAE-9        & 0.225 & 0.266 & 0.268 & 0.259 & 0.262 & \(\mathbf{0.043}\) \\
Dilbert       & 0.980 & 0.929 & 0.946 & 0.953 & 0.927 & 0.053 \\
Miami Housing & 0.885 & 0.804 & 0.825 & 0.859 & 0.794 & 0.091 \\
\bottomrule
\end{tabular}
\end{table}

\paragraph{Conclusion.}
Across two positive-pair constructions, the tabular
experiments provide a practical complement to our
synthetic analysis.

Holding the objective fixed, changing the kernel
parameterization can substantially affect downstream
performance, as seen for InfoNCE on Forest and Wave
Energy (Table~\ref{tab:dual-tabular}). Conversely,
after selecting the best tested parameterization for
each objective, the spread across losses is at most
$0.05$ in $R^2$ on eight of the ten retained
label-pair datasets
(Table~\ref{tab:dual-best-per-loss}).

These results illustrate both sensitivity to modeling
choices and approximate agreement in downstream utility.
They are consistent with the central observation that
discrepancy and parameterization jointly shape
representation learning, but probe scores do not
directly identify the recovered principal functions
or isolate the curvature mechanism.

\newpage
\section*{NeurIPS Paper Checklist}


\begin{enumerate}

\item {\bf Claims}
    \item[] Question: Do the main claims made in the abstract and introduction accurately reflect the paper's contributions and scope?
    \item[] Answer: \answerYes{} 
    \item[] Justification: We summarize the contributions of the paper in Section 1.
    \item[] Guidelines:
    \begin{itemize}
        \item The answer \answerNA{} means that the abstract and introduction do not include the claims made in the paper.
        \item The abstract and/or introduction should clearly state the claims made, including the contributions made in the paper and important assumptions and limitations. A \answerNo{} or \answerNA{} answer to this question will not be perceived well by the reviewers. 
        \item The claims made should match theoretical and experimental results, and reflect how much the results can be expected to generalize to other settings. 
        \item It is fine to include aspirational goals as motivation, as long as it is clear that these goals are not attained by the paper. 
    \end{itemize}

\item {\bf Limitations}
    \item[] Question: Does the paper discuss the limitations of the work performed by the authors?
    \item[] Answer: \answerYes{} 
    \item[] Justification: We discuss the limitations in Section~\ref{sec:discussion}.

\item {\bf Theory assumptions and proofs}
    \item[] Question: For each theoretical result, does the paper provide the full set of assumptions and a complete (and correct) proof?
    \item[] Answer: \answerYes{} 
    \item[] Justification: All Assumptions are stated clearly in the main body and all proofs are given in the main paper or in the Appendix.

    \item {\bf Experimental result reproducibility}
    \item[] Question: Does the paper fully disclose all the information needed to reproduce the main experimental results of the paper to the extent that it affects the main claims and/or conclusions of the paper (regardless of whether the code and data are provided or not)?
    \item[] Answer: \answerYes{} 
    \item[] Justification: Experiments are described in Section~\ref{sec: exp} and all instructions necessary for reproducing the experiments are available in a separate EXPERIMENTS.md file available in the code provided.

\item {\bf Open access to data and code}
    \item[] Question: Does the paper provide open access to the data and code, with sufficient instructions to faithfully reproduce the main experimental results, as described in supplemental material?
    \item[] Answer: \answerYes{} 
    \item[] Justification: Code is uploaded with the submission in zip format.

\item {\bf Experimental setting/details}
    \item[] Question: Does the paper specify all the training and test details (e.g., data splits, hyperparameters, how they were chosen, type of optimizer) necessary to understand the results?
    \item[] Answer: \answerYes{} 
    \item[] Justification: We detail everything in section~\ref{sec: exp} and in the Appendix.

\item {\bf Experiment statistical significance}
    \item[] Question: Does the paper report error bars suitably and correctly defined or other appropriate information about the statistical significance of the experiments?
    \item[] Answer: \answerNo{} 
    \item[] Justification: The main contributions of the paper are primarily theoretical and are not sensitive to the reporting of error bars.

\item {\bf Experiments compute resources}
    \item[] Question: For each experiment, does the paper provide sufficient information on the computer resources (type of compute workers, memory, time of execution) needed to reproduce the experiments?
    \item[] Answer: \answerYes{} 
    \item[] Justification: For the tabular data experiments we have used 10 L40S GPUs on Modal, rest were done on Macbook CPU with Apple M4 chip.
    
\item {\bf Code of ethics}
    \item[] Question: Does the research conducted in the paper conform, in every respect, with the NeurIPS Code of Ethics \url{https://neurips.cc/public/EthicsGuidelines}?
    \item[] Answer: \answerYes{} 
    \item[] Justification: The authors have read and comply with the NeurIPS Code of Ethics.

\item {\bf Broader impacts}
    \item[] Question: Does the paper discuss both potential positive societal impacts and negative societal impacts of the work performed?
    \item[] Answer: \answerNA{} 
    \item[] Justification: The authors acknowledge that the current submission, like any research, has potential for both positive and negative societal impact, but our theoretical work here has no direct path to any negative applications.
    
\item {\bf Safeguards}
    \item[] Question: Does the paper describe safeguards that have been put in place for responsible release of data or models that have a high risk for misuse (e.g., pre-trained language models, image generators, or scraped datasets)?
    \item[] Answer: \answerNA{} 
    \item[] Justification: We present a foundational work in the field of machine learning that does not pose a direct risk for misuse. The primary contributions of this paper are theoretical.

\item {\bf Licenses for existing assets}
    \item[] Question: Are the creators or original owners of assets (e.g., code, data, models), used in the paper, properly credited and are the license and terms of use explicitly mentioned and properly respected?
    \item[] Answer: \answerNA{} 
    \item[] Justification: We use existing benchmark datasets described in Appendix D; explicit license information is not provided for every dataset. All references and the authors of original works have been clearly cited in the paper.

\item {\bf New assets}
    \item[] Question: Are new assets introduced in the paper well documented and is the documentation provided alongside the assets?
    \item[] Answer: \answerNA{} 
    \item[] Justification: No new assets released.

\item {\bf Crowdsourcing and research with human subjects}
    \item[] Question: For crowdsourcing experiments and research with human subjects, does the paper include the full text of instructions given to participants and screenshots, if applicable, as well as details about compensation (if any)? 
    \item[] Answer: \answerNA{} 
    \item[] Justification: The paper does not involve crowdsourcing or research with human subjects.

\item {\bf Institutional review board (IRB) approvals or equivalent for research with human subjects}
    \item[] Question: Does the paper describe potential risks incurred by study participants, whether such risks were disclosed to the subjects, and whether Institutional Review Board (IRB) approvals (or an equivalent approval/review based on the requirements of your country or institution) were obtained?
    \item[] Answer: \answerNA{} 
    \item[] Justification: The paper does not involve crowdsourcing or research with human subjects.

\item {\bf Declaration of LLM usage}
    \item[] Question: Does the paper describe the usage of LLMs if it is an important, original, or non-standard component of the core methods in this research? Note that if the LLM is used only for writing, editing, or formatting purposes and does \emph{not} impact the core methodology, scientific rigor, or originality of the research, declaration is not required.
    \item[] Answer: \answerNA{} 
    \item[] Justification: The core method development in this research does not involve LLMs as any important, original, or non-standard components.

\end{enumerate}

\end{document}